\documentclass[letterpaper,journal]{IEEEtran}
\usepackage{amsmath,amsfonts}
\usepackage{algorithm}
\usepackage{algpseudocode}
\usepackage{array}
\usepackage[caption=false,font=normalsize,labelfont=sf,textfont=sf]{subfig}
\usepackage{textcomp}
\usepackage{stfloats}
\usepackage{url}
\usepackage{verbatim}
\usepackage{graphicx}
\usepackage{pdfpages}
\usepackage{cite}
\usepackage[table]{xcolor}
\usepackage{booktabs} 
\usepackage{xurl} 
\usepackage{hyperref}
\usepackage{amssymb} %
\usepackage{makecell}
\usepackage{capt-of}

\definecolor{ratinggreen}{RGB}{40, 167, 69}
\definecolor{ratingyellow}{RGB}{255, 193, 7}
\newcommand{\greencheck}{{\color{green!70!black}\checkmark}}
\newcommand{\redcross}{{\color{red!70!black}\boldsymbol{\times}}}
\newcommand{\yellowtriangle}{\textcolor{ratingyellow}{\blacktriangle}}

\newif\ifshowaudit
\showaudittrue

\begin{document}
\bstctlcite{TBMEauthorstyle} %

\title{From Segmentation to Downstream Tasks: Agentic 3D Segmentation, Refinement, and Application in 3D Slicer}

\author{Letian Ai, Aravindan Kolandaivelu, Junichi Tokuda, and Yue Chen%
\thanks{This work was supported in part by the National Science Foundation (NSF) Faculty Early Career Development Program (CAREER) under Award 2339202, in part by the Foundational Research in Robotics (FRR) under Award 2514173, and in part by the National Institutes of Health (NIH) under Awards R01NS116148,  R01EB034359,  R01EB038279, and  R01HL183894. \textit{(Corresponding author: Yue Chen.)}}%
\thanks{Letian Ai is with the George W. Woodruff School of Mechanical Engineering, Georgia Institute of Technology, Atlanta, GA 30332 USA (e-mail: lai30@gatech.edu).}%
\thanks{Aravindan Kolandaivelu is with the School of Medicine, Johns Hopkins University, Baltimore, MD 21218 USA (e-mail: akoland1@jhmi.edu).}%
\thanks{Junichi Tokuda is with the Department of Radiology, Brigham and Women's Hospital, Harvard Medical School, Boston, MA 02115 USA (e-mail: tokuda@bwh.harvard.edu).}%
\thanks{Yue Chen is with the Wallace H. Coulter Department of Biomedical Engineering, Georgia Institute of Technology/Emory University, Atlanta, GA 30332 USA (e-mail: yue.chen@bme.gatech.edu).}%
}

\markboth{}{}

\maketitle

\begin{abstract}
\textit{Objective}: Biomedical imaging tasks, ranging from anatomical modeling to surgical planning, often require accurate 3D segmentations tailored to their specific objectives. Existing segmentation agents primarily focus on mask generation and provide limited support for combining task-specific refinement with downstream operations. \textit{Methods}: We present SlicerAgentKit, an open-source toolkit that enables large language model (LLM) agents to perform 3D segmentation, refinement, and downstream tasks within a unified workflow. We develop four complementary tools for generating initial segmentations from free-text requests, removing disconnected artifacts, trimming unwanted regions, and recovering missing anatomy. The framework connects external LLM agents to 3D Slicer through an extensible interface, allowing users to combine these tools with existing imaging functions in reusable workflows. \textit{Results}: On Pediatric-CT-SEG, island removal followed by filling increased mean Dice from 76.18 to 78.59. Under simulated user input, refinement improved the mean Dice across all five evaluation datasets, with the largest relative gain of 15.43\% on AortaSeg24.  The framework was evaluated through four workflows involving cardiac modeling, lung tumor assessment, catheter navigation simulation, and liver resection planning. Distinct LLM agent frameworks executed the workflow, with all 80 runs satisfying predefined task-specific criteria.
\textit{Conclusion}: The four agentic tools supported task-specific segmentation and refinement across datasets, and different agent frameworks successfully completed representative biomedical imaging tasks.
\textit{Significance}:
SlicerAgentKit bridges the gap between automated segmentation and downstream biomedical imaging applications, enabling LLM agents to orchestrate segmentation, refinement, and task-specific operations within a unified imaging environment. The source code is available at \url{https://github.com/BM2Lab/SlicerAgentKit}. 

\end{abstract}

\begin{IEEEkeywords}
Medical image segmentation, large language model agents, segmentation refinement, 3D Slicer.
\end{IEEEkeywords}

\section{Introduction}

Biomedical imaging tasks, including anatomical modeling, quantitative analysis, procedural simulation, and surgical planning, often rely on accurate 3D medical image segmentation~\cite{chupetlovska2025esr}. An initial segmentation may require correction because it contains disconnected false-positive components, extends into adjoining structures, or omits parts of the target. Even an anatomically accurate segmentation may require further adjustment because the desired anatomical extent depends on the intended application~\cite{trimpl2022beyond}. Completing the task also requires subsequent operations, such as statistical analysis, model export, or segmentation-guided planning, which vary considerably in nature and complexity. A practical system should therefore support the entire workflow, from initial segmentation and task-specific refinement to the execution of downstream operations.

 \begin{figure}[!t]
  \centering
  \includegraphics[width=\columnwidth]{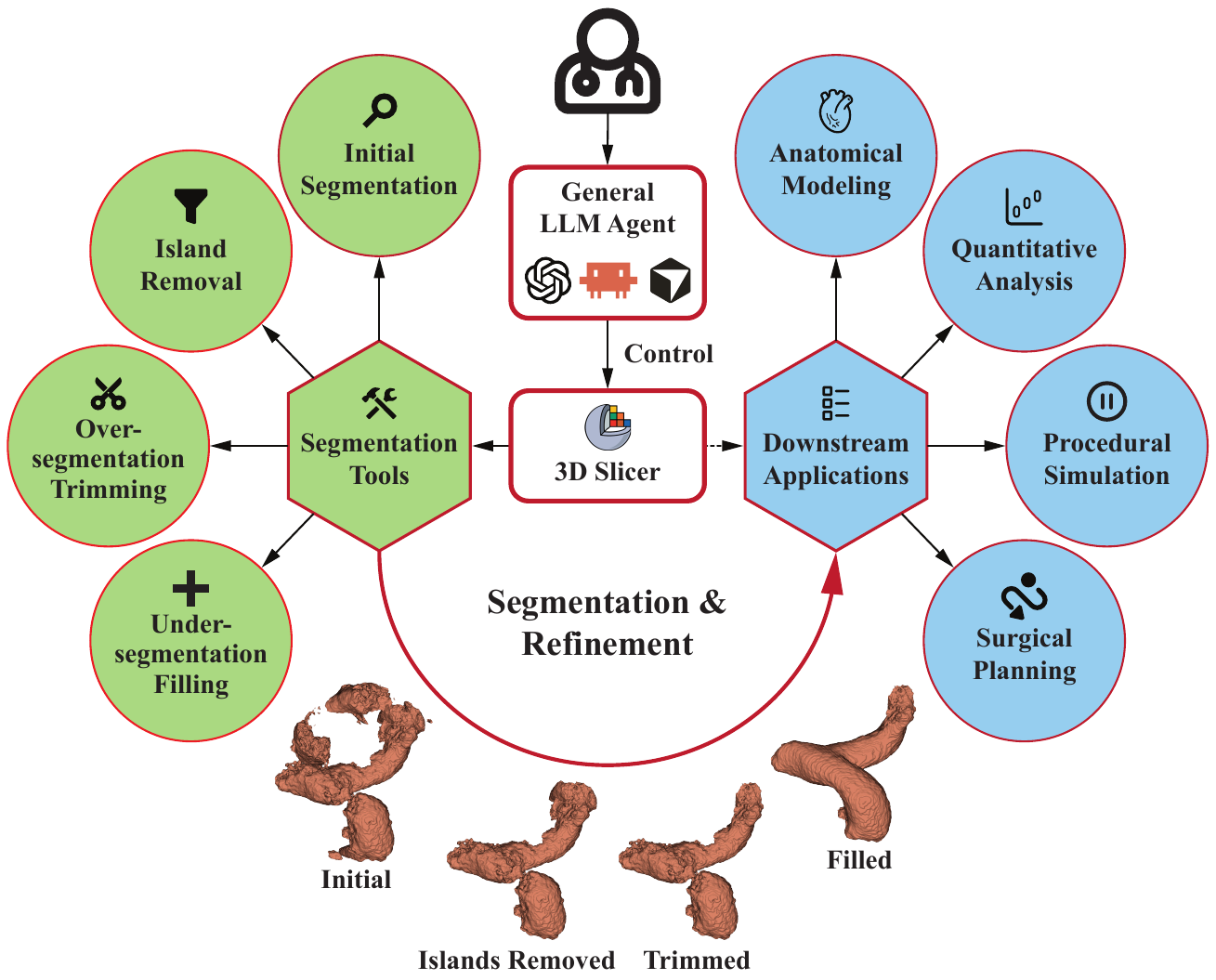}
  \caption{Conceptual overview of SlicerAgentKit. A general-purpose LLM agent coordinates 3D segmentation and refinement tools with existing 3D Slicer operations to support diverse downstream tasks, including anatomical modeling, quantitative analysis, procedural simulation, and surgical planning. }
  \label{fig:teaser}
\end{figure}

Advances in large language models (LLMs) offer a promising avenue for coordinating the diverse operations involved in biomedical imaging workflows. Their ability to interpret open-ended user requests, plan multistep procedures, and invoke external tools makes them particularly suited to orchestrating segmentation and downstream tasks. LLM-based segmentation models integrate language representations with mask decoders to generate segmentation masks directly from natural language queries~\cite{lai2024lisa,rasheed2024glamm,ren2024pixellm,bai2024m3d,wu2025unibiomed}. Alternatively, LLM agents invoke specialist segmentation models~\cite{li2024mmedagent} and can iteratively inspect predicted masks and select corrective prompts through learned policies~\cite{jiang2026ibisagent,liu2026medsam}. Both approaches primarily focus on generating anatomically accurate masks, with limited support for the task-specific adjustments required by diverse downstream applications.

Researchers have also explored the use of LLM agents to coordinate broader biomedical imaging workflows. Radiology agents invoke segmentation alongside measurement, report generation, and question answering~\cite{li2024mmedagent,fallahpour2025medrax}. Guideline-aware agents delineate target volumes for radiotherapy~\cite{kim2026guideline}, and pathology agents combine whole-slide navigation, nuclei segmentation, and quantification with diagnostic reasoning~\cite{vaidya2025nova,chen2026toward}. These systems often rely on custom interfaces and predefined tool sets that duplicate functionality already available in established imaging platforms. Training LLMs for specific tool sets may further limit extensibility and hinder the adoption of newer general-purpose models. Moreover, many systems return answers, reports, or masks without providing editable results in the imaging environment where clinicians continue their work.
Recent work has enabled LLM agents to operate existing imaging software, including the napari viewer~\cite{royer2024omega} and 3D Slicer~\cite{zhaoyouj_mcpslicer,jumbojing_slicerclaw,puxuntu_sliceragent}. However, these systems offer limited support for task-specific segmentation refinement and for complete workflows that connect segmentation to downstream tasks.

To address the limited support for task-specific segmentation refinement and the lack of integration with established imaging workflows, we propose a framework that integrates segmentation, refinement, and downstream operations in a single imaging environment (Fig.~\ref{fig:teaser}). We select 3D Slicer~\cite{fedorov20123d} as the host platform for its extensive collection of medical image computing tools and extensible architecture. We implement the proposed framework as SlicerAgentKit, an open-source toolkit that connects external LLM agents to Slicer through a local bridge, enabling scene inspection, manipulation, and access to existing imaging functions. Within this framework, the LLM agent interprets user requests and orchestrates segmentation, refinement, and downstream operations, while the user retains control over decisions requiring anatomical expertise and task-specific judgment.

The main contributions of this work are as follows.
\begin{itemize}
    \item We develop an agent-controllable 3D Slicer architecture that exposes segmentation tools and Slicer operations through a local command-line bridge. Its uniform operation template, customizable skill files, and external-agent design support interchangeable LLM agents and extensible user workflows.
    
    \item We introduce four complementary tools for initial 3D segment generation, island removal, oversegmentation trimming, and undersegmentation filling. This mixed-initiative design allows agents to automate routine operations while users retain control over task-specific decisions.
    
    \item We comprehensively evaluate the tools and present agent-executed workflows connecting segmentation and refinement to four representative downstream tasks.
\end{itemize}

\section{Method}
\label{sec:method}

\begin{figure*}[!t]
  \centering
  \includegraphics[width=\textwidth]{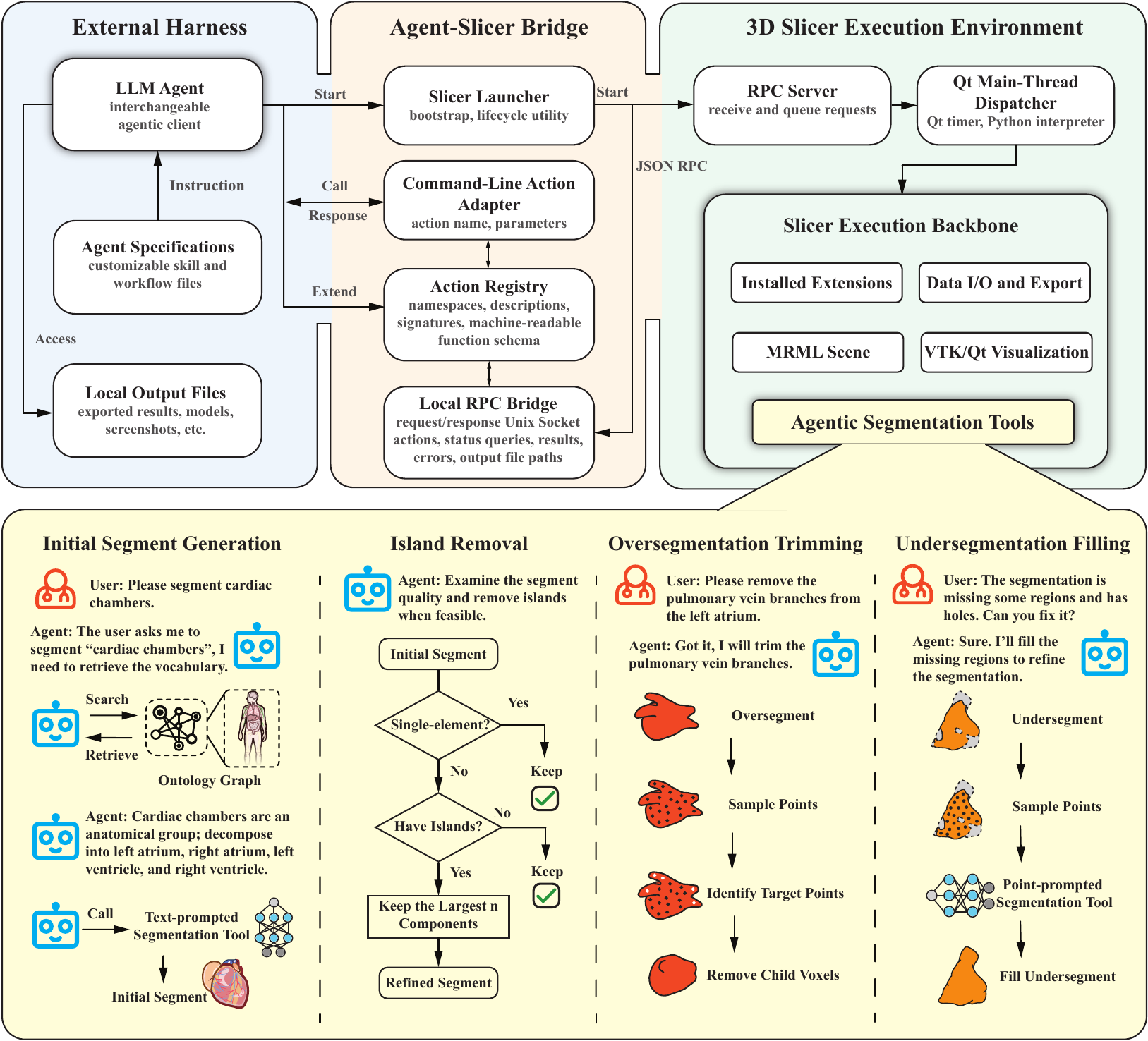}
  \caption{Overview of the SlicerAgentKit architecture and its integrated segmentation tools. Four tools support initial segment generation, island removal, oversegmentation trimming, and undersegmentation filling. An external LLM agent invokes these and other registered Slicer actions through a local bridge.}
  \label{fig:system_diagram}
\end{figure*}

As shown in Fig.~\ref{fig:system_diagram}, SlicerAgentKit connects external LLM agents to 3D Slicer through a local bridge, enabling agents to combine segmentation tools with existing Slicer operations in reusable workflows. To support initial segmentation and refinement for diverse downstream tasks, we develop four complementary tools. Initial segment generation (T1) maps user queries to anatomical vocabulary entries and invokes a text-prompted segmentation model. Island removal (T2) cleans the resulting mask by retaining anatomically appropriate connected components. Oversegmentation trimming (T3) removes unwanted regions specified through numbered markers or semantic instructions, whereas undersegmentation filling (T4) recovers missing regions using a fine-tuned spatially promptable model. These tools can be selectively invoked according to the segmentation errors and downstream task requirements.

\begin{table*}[!ht]
\caption{Feature Summary of LLM-Based Systems for Medical Image Segmentation and Downstream Workflows.}
\centering
\label{tab:feature_comparison}
\resizebox{\textwidth}{!}{
\renewcommand{\arraystretch}{1.5}
\begin{tabular}{l*{8}{c}}
\toprule
\makecell{\textbf{Category}} &
\makecell{\textbf{Native 3D}\\\textbf{Segmentation}} &
\makecell{\textbf{Segmentation}\\\textbf{Correction}} &
\makecell{\textbf{No LLM}\\\textbf{Training}} &
\makecell{\textbf{Interchangeable}\\\textbf{LLM/Agent}} &
\makecell{\textbf{Existing Imaging}\\\textbf{Platform}} &
\makecell{\textbf{Extensible}\\\textbf{Tools}} &
\makecell{\textbf{Reusable}\\\textbf{Workflows}} &
\makecell{\textbf{Downstream}\\\textbf{Tasks}} \\
\midrule
\makecell[l]{Reasoning-segmentation LLMs \cite{lai2024lisa,bai2024m3d,wu2025unibiomed}}
  & $\yellowtriangle$ & $\redcross$ & $\redcross$ & $\redcross$ & $\redcross$ & $\redcross$ & $\redcross$ & $\yellowtriangle$ \\
\makecell[l]{Fine-tuned tool-calling agents \cite{li2024mmedagent,hoopes2024voxelprompt}}
  & $\yellowtriangle$ & $\redcross$ & $\redcross$ & $\redcross$ & $\redcross$ & $\redcross$ & $\redcross$ & $\yellowtriangle$ \\
\makecell[l]{Prompt-based radiology orchestrators \cite{fallahpour2025medrax,gu2026ctflow}}
  & $\yellowtriangle$ & $\redcross$ & $\greencheck$ & $\greencheck$ & $\redcross$ & $\greencheck$ & $\redcross$ & $\yellowtriangle$ \\
\makecell[l]{Pathology agents \cite{vaidya2025nova,chen2026toward}}
  & $\redcross$ & $\redcross$ & $\greencheck$ & $\yellowtriangle$ & $\redcross$ & $\yellowtriangle$ & $\redcross$ & $\yellowtriangle$ \\
\makecell[l]{RL-trained segmentation agents \cite{liu2026medsam,jiang2026ibisagent}}
  & $\redcross$ & $\yellowtriangle$ & $\redcross$ & $\redcross$ & $\redcross$ & $\redcross$ & $\redcross$ & $\redcross$ \\
\makecell[l]{Viewer-operating benchmark agent \cite{shen2026medopenclaw}}
  & $\yellowtriangle$ & $\redcross$ & $\greencheck$ & $\greencheck$ & $\greencheck$ & $\yellowtriangle$ & $\redcross$ & $\yellowtriangle$ \\
\makecell[l]{Slicer community agents \cite{zhaoyouj_mcpslicer,jumbojing_slicerclaw,puxuntu_sliceragent}}
  & $\yellowtriangle$ & $\redcross$ & $\greencheck$ & $\greencheck$ & $\greencheck$ & $\yellowtriangle$ & $\yellowtriangle$ & $\yellowtriangle$ \\
\textbf{SlicerAgentKit (ours)}
  & $\greencheck$ & $\greencheck$ & $\greencheck$ & $\greencheck$ & $\greencheck$ & $\greencheck$ & $\greencheck$ & $\greencheck$ \\
\bottomrule
\end{tabular}}

\par\vspace{4pt}
\parbox{\textwidth}{\footnotesize
Note: $\greencheck$ indicates a supported feature, $\yellowtriangle$ partial or limited support, and $\redcross$ no support. RL denotes reinforcement learning. A partial mark means that only some systems in the category support the feature, or that it is limited in scope (e.g., 2D-only correction or reports and measurements only).

}
\end{table*}

\subsection{Slicer Integration and External Agent Interface}
\label{sec:slicer-integration}

As shown in Fig.~\ref{fig:system_diagram}, the proposed architecture comprises an external harness, an agent--Slicer bridge, and the 3D Slicer execution environment. SlicerAgentKit provides the bridge, the four segmentation tools, and reusable workflow specifications. The external harness includes an interchangeable LLM agent, reusable agent specifications, and local output files. The agent specifications comprise skill and workflow files that define how registered actions are composed for a particular task. Each action maps structured agent inputs to a specific Slicer-side operation and returns a structured result. Local output files, including exported segmentations, anatomical models, and screenshots, can be inspected by the agent or reused in subsequent operations.

The agent--Slicer bridge exposes registered actions through a request-driven command-line API and allows new capabilities to be added by registering additional actions. A separate launcher starts Slicer, initializes the bridge, and waits for the local remote procedure call (RPC) service to become available. At runtime, the selected action is serialized as a local JSON-RPC message over a Unix-domain socket and placed in a thread-safe queue by the Slicer-side server. A Qt timer dispatches queued requests to Slicer's main thread, where the requested operation can safely access Slicer's execution substrate and the proposed segmentation tools. The structured result is then returned through the same bridge for inspection or use in subsequent actions.

Slicer maintains the scene for medical image visualization and editing while an external LLM agent coordinates the tools. The user and agent therefore operate on the same Slicer scene, and either can inspect or modify the current segmentation. Because the agent harness runs outside Slicer, users can switch between compatible agents without modifying the bridge protocol. We chose not to embed an LLM runtime within a conventional Slicer extension because it would couple the imaging interface to a particular agent implementation, model provider, and dependency environment. Users can integrate different general-purpose agents with minimal changes to the Slicer infrastructure. Table~\ref{tab:feature_comparison} compares SlicerAgentKit with other frameworks.

\subsection{Initial Segment Generation}
\label{sec:query-vocab}

\subsubsection{Problem Formulation}

T1 uses VoxTell~\cite{rokuss2026voxtell}, a text-prompted segmentation model that maps anatomical concepts to segmentation masks. Trained on a large collection of medical datasets, VoxTell supports an extensive anatomical vocabulary. To make this vocabulary accessible to the agent, we organize it as an ontology graph
\begin{equation}
\mathcal{G}=(\mathcal{V},\mathcal{E}_{h},\mathcal{E}_{x}),
\end{equation}
where nodes in $\mathcal{V}$ are anatomical concepts, $\mathcal{E}_{h}$ contains directed hierarchical edges, and $\mathcal{E}_{x}$ contains cross-region anatomical relations, which let the agent retrieve concepts spanning regions.
The graph organizes approximately 1,000 region-specific vocabulary entries into 11 top-level anatomical regions, including the head and neck, chest, heart, and abdomen. The ontology graph acts as a structured reasoning scaffold that connects a free-text request to supported segmentation concepts.

In practice, free-text requests and segmentation vocabularies differ in both expression and granularity. A request may name one structure directly, combine several structures, use a synonym, or describe an anatomical group whose intended extent is not uniquely determined by its wording.
We therefore formulate query translation as \emph{atomic concept grounding}: given a user request $q$ and a finite vocabulary $\mathcal{V}$, the agent returns a set $\mathcal{C}(q)\subseteq\mathcal{V}$ of canonical concepts that can each be submitted independently to VoxTell.
A selected concept is atomic when it corresponds to a single prompt supported by the segmentation model.
When a request refers to an anatomical group absent from the ontology, the agent decomposes it into supported atomic concepts. Although VoxTell was trained on group-anatomy prompts, its training data cover a finite set of combinations. Decomposition extends the range of requests the agent can process.

\subsection{Island Removal}
Initial masks generated by text-prompted segmentation models may contain small, disconnected foreground regions unrelated to the requested anatomy. These spurious components motivate a cleanup stage before subsequent processing. One common approach to connected-component filtering is to retain only the largest component when the target is a contiguous anatomical structure~\cite{isensee2021nnu,nguyen2025deep}.

The second tool allows the agent to filter connected components according to the target anatomy. We identify components using 26-connectivity~\cite{he2011two}. For masks with multiple components, the agent receives rendered views of the mask, the component count, and the voxel count of each component. Based on the expected number and appearance of the anatomical structures, the agent chooses the number \(n\) of components to retain. For example, the agent may retain the two dominant components for a bilateral target and only the largest component for a contiguous organ surrounded by small fragments.
The tool retains the \(n\) largest components and sets all voxels in the remaining components to background.

\begin{algorithm}[t]
\caption{Marker sampling and Voronoi trimming} \label{alg:point-trim}
\begin{algorithmic}[1]
\Require Foreground mask $V\neq\emptyset$, coordinate map $\mathbf{r}$, marker budget $N\geq1$, Lloyd iterations $L$, user instruction $u$
\Ensure Numbered markers $M$, removal IDs $D$, trimmed mask $V_{\mathrm{trim}}$
\State $K\gets\min(N,|V|)$
\State $M\gets\operatorname{FPS}(V,\mathbf{r},K)$
\State Relax $M$ in physical space for $L$ Lloyd iterations if $K<|V|$, keeping markers in $V$
\State Render $V$ with markers $M$ labeled $1,\ldots,K$
\State Obtain $D$ from the user's marker labels or the agent's interpretation of $u$ and the rendering
\State Partition $V$ into cells $\{C_i\}_{i=1}^{K}$ using $M$ via~\eqref{eq:trim-voronoi}
\State $V_{\mathrm{trim}}\gets V\setminus\bigcup_{i\in D}C_i$ \Comment{Remove child voxels}
\State \Return $M,D,V_{\mathrm{trim}}$
\end{algorithmic}
\end{algorithm}

\subsection{Oversegmentation Trimming}
\label{sec:trim}

An initial segmentation may include connected but unwanted tissue or extend beyond the anatomical region required for a downstream task. T3 translates the requested edit into a spatially defined mask operation. Inspired by Set-of-Mark prompting, which associates visible image regions with labels that an LLM can interpret~\cite{yang2023set}, we place numerically labeled markers on the segmented anatomy. These markers allow the agent to identify regions for removal.

\subsubsection{Numbered Marker Representation}
Let $V$ be the nonempty foreground voxel set, and let $\mathbf{r}(v)$ map voxel $v$ to its physical coordinates in millimeters.
We initialize $K$ markers using farthest-point sampling (FPS) to promote spatial coverage~\cite{qi2017pointnet++}.
We set $K=\min(N,|V|)$, where $N$ is an empirically chosen marker budget. We place the first marker at the voxel farthest from the segment centroid. Given $k-1$ markers $\{m_1,\dots,m_{k-1}\}$, we compute the distance from each foreground voxel to its nearest marker as
\begin{equation}
   d(v)=\min_{1\leq i\leq k-1}
\left\|\mathbf{r}(v)-\mathbf{r}(m_i)\right\|_2,
\qquad v\in V. 
\end{equation}

The next marker is the foreground voxel that maximizes this minimum distance,
\begin{equation}
   m_{k}
=\underset{v\in V}{\operatorname{arg\,max}}\; d(v). 
\end{equation}

We then apply Lloyd relaxation~\cite{lloyd1982least}. At each iteration, we assign each foreground voxel to its nearest marker and compute the centroid of each resulting cell. We move each marker to the foreground voxel nearest its cell's centroid. The resulting markers $M=(m_1,\ldots,m_K)$ receive persistent numerical labels and are displayed on a semitransparent rendering of the mask.

\subsubsection{Marker Selection and Voxel Removal}
Each marker serves as the \emph{parent} of a subset of foreground voxels, defined by nearest-neighbor assignment:
\begin{equation}
 \qquad C_i=\{v\in V:\underset{1\leq i\leq K}{\operatorname{arg\,min}}\,
       \|\mathbf{r}(v)-\mathbf{r}(m_i)\|_2=i\}.
 \label{eq:trim-voronoi}
\end{equation}
Each set $C_i$ is a Voronoi cell restricted to the foreground mask. Together, these cells approximate a centroidal Voronoi tessellation of the segment~\cite{du1999centroidal}.
Given a set of numerical labels $D\subseteq\{1,\ldots,K\}$ selected for removal, the trimmed mask is
\begin{equation}
 V_{\mathrm{trim}}
 =V\setminus\bigcup_{i\in D}C_i.
 \label{eq:trim-mask}
\end{equation}
Thus, selecting a parent marker removes all of its assigned child voxels. The operation preserves voxels assigned to unselected markers and requires no additional segmentation-model inference.
Algorithm~\ref{alg:point-trim} summarizes sampling, selection, and removal.

\subsubsection{User-Guided and Semantic Interaction}
In the primary interaction mode, the user identifies unwanted regions by their displayed marker numbers, which the agent passes to the trimming tool. This preserves user control over the anatomical extent of the edit.
For readily interpretable structures, the agent also accepts semantic instructions.
In this mode, the agent examines the numbered mask renderings and selects the markers corresponding to the regions to be removed.
This optional mode is restricted to regions distinguishable from their rendered morphology and the supplied instruction.

\subsection{Undersegmentation Filling}
\label{sec:undersegmentation Filling}

\begin{algorithm}[t]
\caption{Controllable mask corruption and point sampling}
\label{alg:corrupt}
\begin{algorithmic}[1]
\Require Binary ground-truth mask $G$; target Dice $d^\star$;
scaling factors $\alpha_{\mathrm{amp}}$, $\alpha_{\mathrm{corr}}$, and $\beta$;
point count $n$; Lloyd iterations $L$; island-generation parameters
\Ensure Corrupted mask $M_{\mathrm{corr}}$; point set $P$

\State $R \gets \max_{x\in G}\operatorname{EDT}(G)(x)$
       \Comment{Maximum inscribed radius}
\State $\phi \gets \operatorname{SDF}(G)$;\quad
       $S \gets \{x:\phi(x)\leq(\beta-1)R\}$
       \Comment{Support region}
\State $A \gets \max(\alpha_{\mathrm{amp}}R,\,1)$
       \Comment{Perturbation amplitude}
\State $\sigma \gets \alpha_{\mathrm{corr}}R$
       \Comment{Spatial correlation length}
\State $r \gets A\cdot
       \operatorname{Normalize}\!\left(
       \operatorname{GaussBlur}(\mathcal{N}(0,1),\sigma)\right)$
\While{$\operatorname{Dice}
       \left(\{x\in S:\phi(x)+r(x)<0\},G\right)<d^\star$
       \textbf{and} $A>0.5$}
    \State $A \gets 0.7A$;\quad recompute $r$ using the updated $A$
\EndWhile

\State Use bisection to find $c\geq0$ such that
       $\operatorname{Dice}(M_{\mathrm{base}},G)\approx d^\star$, where
       $M_{\mathrm{base}}\gets
       \{x\in S:\phi(x)+r(x)+c<0\}$
\State Sample island centers outside $S$ and generate noise-deformed
       ellipsoids excluding $G$
\State $M_{\mathrm{corr}}\gets
       M_{\mathrm{base}}\cup\{\text{generated islands}\}$
\State $P\gets
       \operatorname{FPS\text{-}Lloyd}
       \left(\operatorname{Interior}(M_{\mathrm{corr}}),n,L\right)$
\State \Return $M_{\mathrm{corr}},P$
\end{algorithmic}
\end{algorithm}

An initial segmentation may omit anatomical regions or contain internal holes that require correction. Spatially promptable models can recover missing regions through iterative interactions, in which users provide spatial prompts, such as positive clicks, and inspect the updated segmentation after each interaction~\cite{ma2024segment,ma2025medsam2,isensee2025nninteractive}. However, automating this process requires the LLM agent to repeatedly localize missing regions across 2D views and interpret intermediate predictions to determine subsequent spatial prompts. This iterative loop is costly, and uncertainty can accumulate across iterations.

We therefore designed T4 to fill missing regions in a single refinement call. An undersegmented mask often preserves the approximate geometry of the target, providing a spatial prior for refinement. We sample points from this mask using the sampling procedure in Algorithm~\ref{alg:point-trim} and supply them through the positive scribble channel of nnInteractive~\cite{isensee2025nninteractive}. The model uses these spatial cues and the image to predict a refined segmentation.

To make nnInteractive robust to points derived from undersegmented masks, we fine-tune it using synthetically corrupted ground-truth masks. Algorithm~\ref{alg:corrupt} summarizes the corruption and sampling procedure. Each mask is corrupted by adding a spatially correlated random field to its signed-distance field (SDF) and constraining the thresholded mask to a support region \(S\). The deformation parameters, \(\sigma\) and \(A\), scale with the target's maximum inscribed radius \(R\), which is computed from its Euclidean distance transform (EDT). Gaussian blurring converts voxelwise white noise into a spatially correlated random field. The kernel width \(\sigma\) determines the spatial scale of the deformation. We rescale the field to a standard deviation of \(A\), which controls the characteristic magnitude of boundary displacement. A threshold offset $c$ is then adjusted by bisection to obtain a base mask with approximately the prescribed Dice overlap. Optional false-positive islands are subsequently added outside the support region. Finally, the same FPS--Lloyd procedure extracts points from the corrupted mask. These points serve as imperfect spatial prompts during training.

FPS--Lloyd sampling promotes broad and approximately uniform coverage of the input segment, but all sampled points remain inside the current mask. The points may therefore span only part of the target anatomy. As a result, the refined prediction may omit previously accepted foreground voxels while recovering missing regions. We consequently use a union operation by default:
\begin{equation}\label{union operation}
V_{\mathrm{T4}}=V_{\mathrm{in}}\cup{V}_{\mathrm{nnI}},  
\end{equation}

where \(V_{\mathrm{in}}\) is the current input mask, typically selected by T2, and \({V}_{\mathrm{nnI}}\) is the fine-tuned nnInteractive prediction. This operation preserves the existing segmentation while adding regions recovered by T4, thereby preventing unintended shrinkage.

\section{Experiments}
\subsection{Experiment Setup and Implementation Details}
Our evaluation addressed three questions. First, can the proposed tools effectively generate and refine segmentations? Section~\ref{sec:exp-comparison} assesses T1--T4 on an out-of-domain dataset, and Section~\ref{sec:exp-1} further evaluates whether query decomposition improves the segments that T1 generates. Second, can an agent use each refinement tool to correct a mask in a single call? Sections~\ref{sec:exp-3} and~\ref{sec:exp-4} compare T3 and T4 with interaction-intensive alternatives and evaluate T3 with agent-selected markers. Third, does the SlicerAgentKit architecture allow different LLM agents to operate these tools in downstream tasks? Section~\ref{sec:exp-usecases} evaluates four general-purpose agent frameworks executing complete Slicer workflows, in which the agents invoked T1--T4 themselves.

We used five public 3D medical imaging datasets for evaluation: MM-WHS~\cite{zhuang2016multi}, BTCV~\cite{landman2015miccai}, AortaSeg24~\cite{imran2026multi}, PDDCA~\cite{raudaschl2017evaluation}, and Pediatric-CT-SEG~\cite{jordan2022pediatric}. These datasets cover cardiac, abdominal, vascular, head-and-neck, and pediatric whole-body anatomy in computed tomography (CT) and magnetic resonance imaging (MRI) scans.
Pediatric-CT-SEG was not included in VoxTell training and served as the out-of-domain benchmark for comparison with other methods. MM-WHS, BTCV, AortaSeg24, and PDDCA overlap the training distribution of VoxTell and were used to complement the evaluation of the segmentation tools. This design allowed us to characterize tool behavior across diverse anatomical settings while reserving an unseen dataset for the principal cross-method comparison. Paired differences are reported with $p$-values from two-sided Wilcoxon signed-rank tests on per-scan mean differences, Holm-corrected across all comparisons.

We evaluated T1--T4 using each dataset's native anatomical labels as text prompts for T1. We also evaluated T1 on synthesized group queries.
T3 uses 20 markers by default. 
For T4, we fine-tuned nnInteractive on 19 public CT and MRI datasets covering a broad range of anatomical structures (Supplementary Section~S1). None of the five evaluation datasets was used during fine-tuning. Starting from pretrained nnInteractive weights, we fine-tuned the model for two epochs using AdamW with a learning rate of \(10^{-5}\) and a batch size of 4 on an NVIDIA RTX PRO 6000 Blackwell GPU. The objective combined cross-entropy and Dice losses. We used an NVIDIA RTX 5090 GPU for inference.

\begin{table*}[!t]
  \centering
  \caption{Mean Dice similarity coefficient (DSC) on the Pediatric-CT-SEG benchmark (0--100 scale).}
  \label{tab:pediatric_comparison}
  \scriptsize
  \setlength{\tabcolsep}{2pt}
  \renewcommand{\arraystretch}{1.0}
  \begin{tabular*}{\textwidth}{
    @{\extracolsep{\fill}}l*{16}{r}@{}
  }
    \toprule
    Method
    & Heart & Liver & Spleen & Panc. & Stom. & GB & Duod. & Esoph. & SC
    & L-Kid. & R-Kid. & L-Lung & R-Lung & L-Adr. & R-Adr. & Mean \\
    \midrule

    \multicolumn{17}{l}{Segmentation foundation models} \\
    \midrule
    TotalSegmentator \cite{wasserthal2023totalsegmentator}
    & 84.63 & 95.59 & 90.04 & 75.80
    & \cellcolor{gray!20}\textbf{85.28}
    & 78.00 & 47.27 & 64.21 & 73.39
    & 94.27 & 93.66 & 93.11 & 92.38 & 29.78 & 38.15 & 75.70 \\
    \addlinespace[2pt]
    
    VISTA3D \cite{he2025vista3d}
    & 84.43 & 95.39 & 91.81 & 76.07 & 84.08 & 82.00 & 50.20 & 61.79
    & 72.30 & 92.46 & 91.69 & 93.12 & 91.84 & 30.88 & 37.51 & 75.70 \\
    \addlinespace[2pt]

    SegVol \cite{du2024segvol}
    & 0.00 & 95.56 & 92.07 & 73.27 & 74.86 & 56.96 & 49.87 & 60.20
    & 0.09 & 83.66 & 90.57 & 92.37 & 87.23 & 33.20 & 41.01 & 62.06 \\
    \addlinespace[2pt]

    BiomedParse v2 \cite{zhao2025boltzmann}
    & 85.73
    & \cellcolor{gray!20}\textbf{96.41}
    & 92.98 & 77.24 & 82.01 & 81.57 & 53.77 & 68.07 & 0.00
    & \cellcolor{gray!20}95.49
    & \cellcolor{gray!20}94.95
    & 60.89 & 47.01 & 28.40 & 21.24 & 65.72 \\
    \addlinespace[2pt]

    SAT \cite{zhao2025large}
    & \cellcolor{gray!20}\textbf{88.92}
    & 95.69 & 91.15 & 74.75 & 59.78 & 83.54 & 56.00 & 65.11 & 76.82
    & 93.92 & 93.52 & 91.25 & 91.72 & 36.55 & 40.67 & 75.96 \\

    \midrule
    \multicolumn{17}{l}{LLM-enabled segmentation agents} \\
    \midrule
    Citrus-V$^\dagger$ \cite{wang2025citrus}
    & 64.81 & 91.57 & 83.14 & 45.28 & 53.13 & 61.65 & 17.79 & 20.04
    & 0.80 & 65.35 & 80.94 & 3.51 & 63.37 & 11.79 & 24.84 & 45.87 \\
    \addlinespace[2pt]

    UniBiomed$^\dagger$ \cite{wu2025unibiomed}
    & 30.48 & 93.34 & 75.46 & 49.65 & 50.57 & 76.94 & 36.06 & 43.75
    & 0.25 & 73.29 & 71.38 & 16.99 & 4.56 & 26.98 & 15.87 & 44.37 \\
    \addlinespace[2pt]

    IBISAgent$^{\dagger}$ \cite{jiang2026ibisagent}
    & 57.03 & 70.25 & 17.02 & 4.63 & 19.88 & 0.44 & 2.93 & 1.97
    & 9.67 & 41.16 & 46.17 & 58.38 & 65.48 & 0.54 & 0.02 & 26.37 \\
    \addlinespace[2pt]

    MedSAM-Agent$^{\dagger}$ \cite{liu2026medsam}
    & 56.77 & 78.11 & 70.73 & 30.40 & 63.66 & 56.22 & 22.69 & 36.27
    & 0.03 & 83.94 & 87.09 & 63.63 & 65.43 & 32.91 & 26.53 & 51.63 \\

    \midrule
    \multicolumn{17}{l}{\textbf{Ours}} \\
    \midrule
    T1 (VoxTell \cite{rokuss2026voxtell})
    & 53.25 & 95.27 & 91.37 & 77.09 & 76.32 & 82.36 & 58.93 & 66.87
    & 85.71 & 93.70 & 93.25 & 93.66 & 93.82 & 37.97 & 43.17 & 76.18 \\
    \addlinespace[2pt]

    +T2
    & 53.55 & 95.27 & 91.82 & 78.03 & 76.59 & 82.84 & 59.50 & 67.03
    & 85.72 & 93.76 & 93.28 & 93.81 & 94.21 & 38.19 & 43.33 & 76.46 \\
    \addlinespace[2pt]

    +T2$\rightarrow$T3$^\ddagger$
    & 53.15 & 95.27 & 93.30 & 80.07 & 79.66 & 83.10 & 61.66 & 67.88
    & 86.06 & 94.34 & 94.64 & 93.24 & 94.85 & 46.60 & 51.17 & 78.33 \\
    \addlinespace[2pt]

    +T2$\rightarrow$T4
    & 65.15 & 95.94
    & \cellcolor{gray!20}93.20
    & \cellcolor{gray!20}79.27
    & 79.45
    & \cellcolor{gray!20}84.12
    & \cellcolor{gray!20}63.56
    & \cellcolor{gray!20}69.72
    & \cellcolor{gray!20}86.40
    & 94.95 & 93.76
    & \cellcolor{gray!20}93.91
    & \cellcolor{gray!20}94.24
    & \cellcolor{gray!20}39.77
    & \cellcolor{gray!20}45.47
    & \cellcolor{gray!20}78.59 \\
    \addlinespace[2pt]

    +T2$\rightarrow$T3$\rightarrow$T4$^\ddagger$
    & 64.81 & 95.94 & 95.11 & 82.23 & 84.57 & 84.57 & 66.37 & 71.40
    & 87.18 & 95.74 & \textbf{95.75} & 94.95 & 95.57 & 50.79 & 55.15 & 81.34 \\
    \addlinespace[2pt]

    +T2$\rightarrow$T4$\rightarrow$T3$^\ddagger$
    & 64.92 & 95.83 & 94.93 & 81.91 & 83.34 & 84.51 & 66.31 & 70.81
    & 87.26 & 95.48 & 95.47 & 93.99 & 94.02 & 48.97 & 54.81 & 80.84 \\
    \addlinespace[2pt]

    Best$^\ddagger$
    & 66.04 & 96.05
    & \textbf{95.21}
    & \textbf{82.48}
    & 84.72
    & \textbf{84.64}
    & \textbf{66.88}
    & \textbf{71.52}
    & \textbf{87.29}
    & \textbf{95.75}
    & \textbf{95.75}
    & \textbf{95.69}
    & \textbf{95.93}
    & \textbf{51.33}
    & \textbf{56.41}
    & \textbf{81.71} \\
    \bottomrule
  \end{tabular*}

  \par\vspace{4pt}
  \begin{minipage}{\textwidth}
    \scriptsize
    Panc.: pancreas; Stom.: stomach; GB: gallbladder; Duod.: duodenum;
    Esoph.: esophagus; SC: spinal canal; L-/R-Kid.: left/right kidney;
    L-/R-Lung: left/right lung; L-/R-Adr.: left/right adrenal gland. 
    $^\dagger$We evaluated these 2D methods on axial slices containing ground-truth annotations. This restriction may favor them by excluding false positives on other slices. We evaluated the remaining methods on complete volumes.
    $^\ddagger$Oracle-assisted result.
     For each anatomy--case pair, \textit{Best} selects the highest-Dice state among T2, T2$\rightarrow$T3, T2$\rightarrow$T4, T2$\rightarrow$T3$\rightarrow$T4, and T2$\rightarrow$T4$\rightarrow$T3.
     \raisebox{0pt}[0pt][0pt]{%
  \setlength{\fboxsep}{0.8pt}%
  \colorbox{gray!20}{Gray}%
} shading marks the highest score among the
    12 methods evaluated without oracle assistance. \textbf{Bold} indicates the
    highest score across all 16 methods.
    
  \end{minipage}
    
    \vspace{10pt}
  \centering
  \includegraphics[width=\textwidth]{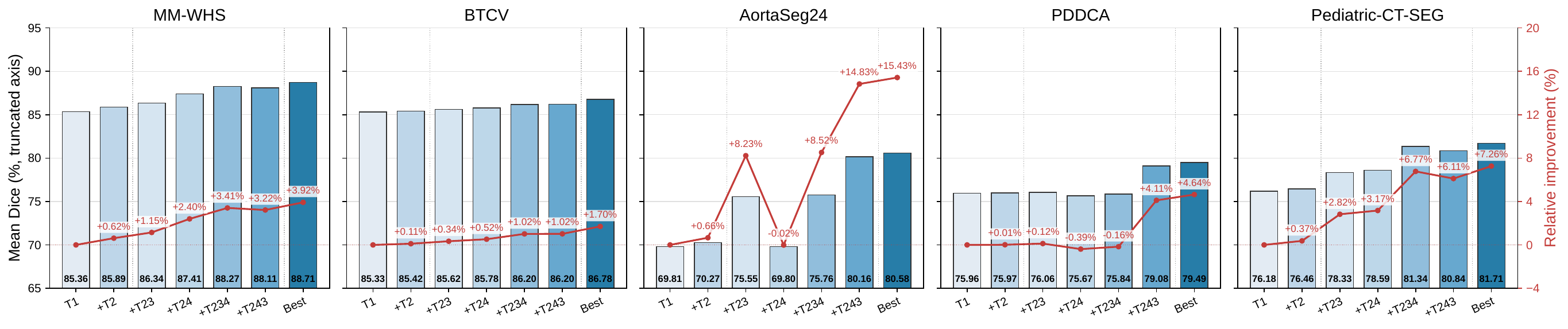}
  \captionof{figure}{Refinement trajectories across the five evaluation datasets. 
Bars show mean DSC after T1, after T2, and after applying T3, T4, or both in either order to the T2 output. For each anatomy--case pair, \textit{Best} selects the highest DSC among T2 and the four subsequent refinement options. The red line shows the relative improvement over T1. }
  \label{fig:refinement stages}

  \vspace{10pt}
  \centering
  \includegraphics[width=\textwidth]{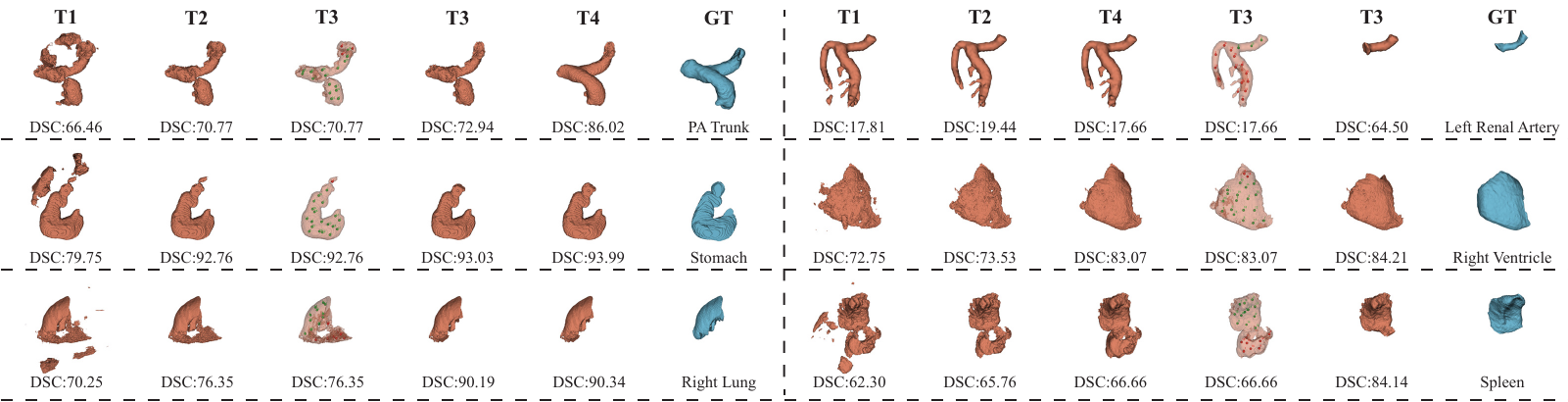}
  \captionof{figure}{Representative refinement examples selected from the evaluation datasets. The left and right groups show the T1$\rightarrow$T2$\rightarrow$T3$\rightarrow$T4 and T1$\rightarrow$T2$\rightarrow$T4$\rightarrow$T3 trajectories, respectively. In each group, the first T3 panel shows the sampled markers and the second shows the trimmed mask. GT denotes ground truth.}
  \label{fig:segment examples}

\end{table*}

\subsection{Segmentation and Refinement Quality of the Tool Chain}
\label{sec:exp-comparison}
We evaluated the quality of the initial T1 segmentations and the effect of refinement with T2--T4 on Pediatric-CT-SEG ($n=20$). Table~\ref{tab:pediatric_comparison} compares the tool chain with five segmentation foundation models (TotalSegmentator, VISTA3D, SegVol, BiomedParse v2, and SAT) and four LLM-enabled segmentation agents (Citrus-V, UniBiomed, IBISAgent, and MedSAM-Agent). It reports results after T1 and T2 and after applying T3 and T4 individually or in either order to the T2 output.

For T1, we prompted VoxTell directly with each native anatomy label. For T2, we used GPT-5.6 Sol with the island-removal prompt in Supplementary Section~S2. T3 removes regions specified by the user. To evaluate T3 at scale and compensate for the absence of user interaction, we constructed a reproducible oracle-assisted protocol in which T3 sampled 20 markers and selected those located outside the ground-truth mask for removal. In this comparison, trajectories containing T3 therefore measure performance under idealized corrective guidance. Sections~\ref{sec:exp-3-2} and~\ref{sec:exp-usecases} describe how agents used T3 without oracle guidance. We evaluated T3 and T4 individually and in both orders because the appropriate sequence depends on the observed segmentation error. For each anatomy--case pair, we selected the highest Dice similarity coefficient (DSC) among the T2 output and the four refinement options. We report the mean of these maxima as \textit{Best}.

VoxTell reached a mean DSC of 76.18, comparable to the scores of SAT, VISTA3D, and TotalSegmentator. Given this comparable accuracy and its broader supported vocabulary~\cite{rokuss2026voxtell}, we selected VoxTell as the default T1 backend. Without oracle input, T2$\rightarrow$T4 reached 78.59, 2.13 points above T2 ($p<0.001$). With oracle-assisted trimming and retrospective selection, the \textit{Best} result reached 81.71, 5.53 points above T1.
Fig.~\ref{fig:refinement stages} reports the corresponding refinement trajectories on the four datasets within VoxTell's training distribution and the Pediatric-CT-SEG dataset. Fig.~\ref{fig:segment examples} shows representative segmentation and refinement examples. The preferred refinement order varied across datasets. Applying T4 directly after T2 reduced DSC from 70.27 to 69.80 on AortaSeg24 and from 75.97 to 75.67 on PDDCA. Unconditional filling can add false-positive volume when excess anatomy is already present. Subsequent T3 trimming raised these scores to 80.16 and 79.08, respectively. Conversely, T3$\rightarrow$T4 performed better on MM-WHS and Pediatric-CT-SEG, whereas the two orders were nearly identical on BTCV. Thus, T4 alone helps when missing anatomy dominates the error but should be followed by T3 when excess anatomy is present. No fixed refinement order was uniformly optimal.

Together, these results answer the first question: T1 produced initial segments comparable to those of the strongest segmentation foundation models, and T2--T4 refined them further on every dataset. They also support exposing T3 and T4 as optional, composable tools instead of enforcing a fixed processing cascade. Through the Slicer integration, users, assisted by external agents, can inspect the current mask, decide which corrections to invoke and in which order, and pass the resulting segmentation directly to downstream operations. Section~\ref{sec:exp-usecases} demonstrates these capabilities in complete application workflows.

\begin{table*}
  \centering
  \caption{Direct prompting versus decomposition of group-anatomy queries with VoxTell.}
  \label{tab:l1_llm_general}
  \footnotesize
  \setlength{\tabcolsep}{1.5pt}
  \renewcommand{\arraystretch}{1.15}
  \newcommand{\dup}[1]{\,{\scriptsize(+#1)}}

  \begin{tabular*}{\textwidth}{@{\extracolsep{\fill}}l*{9}{c}@{}}
    \toprule
    &
    \shortstack{Direct} &
    \shortstack{GPT-5.6 Sol} &
    GPT-5 &
    \shortstack{Claude\\Opus 5} &
    \shortstack{Claude\\Opus 4.8} &
    \shortstack{Gemini\\3.8 Flash} &
    \shortstack{Gemini\\3.6 Flash} &
    \shortstack{Qwen3.8 27B} &
    \shortstack{Qwen3.6 27B} \\
    \midrule
    Mean DSC
    & 63.36
    & 86.44\dup{23.09}
    & 86.45\dup{23.09}
    & 86.76\dup{23.40}
    & 87.08\dup{23.73}
    & {88.25}\dup{24.89}
    & 87.59\dup{24.24}
    & 87.60\dup{24.24}
    & 86.46\dup{23.10} \\
    \bottomrule
  \end{tabular*}

  \par\vspace{4pt}
  \begin{minipage}{\textwidth}
    \scriptsize
    Values in parentheses give the improvement over direct prompting in DSC
    points, calculated before rounding. \textit{MM-WHS (7):} cardiac chamber blood cavities; atrial blood cavities;
    ventricular blood cavities; left-sided cardiac chamber blood cavities;
    right-sided cardiac chamber blood cavities; left ventricular substructures;
    proximal great arterial trunks. \textit{BTCV (4):} esophagogastric tract; Two abdominal great vessels;
    hepatosplenic organs; upper abdominal solid organs. \textit{AortaSeg24 (2):} supra-aortic trunks; aorta.
  \end{minipage}
\end{table*}

\subsection{Effect of Query Decomposition on Segmentation of Anatomical Groups}
\label{sec:exp-1}
We examined whether decomposing a group-anatomy query into atomic concepts improves segmentation compared with submitting the query directly. Because the five datasets contain few native group labels, we used GPT-5.6 Sol to synthesize anatomically meaningful group queries from their native label definitions. Each query combined at least two labels, and its ground truth was defined as the union of their reference masks. To focus the evaluation on semantic decomposition, we excluded literal enumerations using ``and'' or ``with'' when the constituent structures were already stated explicitly. Such requests can be separated deterministically after vocabulary matching and therefore do not require the agent to infer the meaning of a group concept.
The synthesis produced 23 distinct queries. Ten were \emph{bilateral} queries that referred to the left and right instances of one structure, such as ``bilateral kidneys.'' The remaining 13 were \emph{general} queries that used a collective term for different structures, such as ``atrial blood cavities.''
Supplementary Section~S3 provides the synthesis protocol, complete query-to-label mapping, and prompts.

A fixed left/right expansion rule can identify the two constituents of each bilateral query. The rule-based decomposition achieved a mean DSC of 74.93 with VoxTell, compared with 75.55 for direct prompting, a difference of $-0.62$ points. VoxTell handled these laterality-collapsed terms effectively without decomposition, consistent with its use of synthesized group-anatomy prompts during training~\cite{rokuss2026voxtell}. We therefore evaluated LLM-based decomposition on the 13 general queries. As shown in Table~\ref{tab:l1_llm_general}, all eight LLMs increased the average DSC from 63.36 to 86.44--88.25, corresponding to gains of $+23.09$ to $+24.89$ points. For the reference model, GPT-5.6~Sol, the gain was $+23.09$ ($p<0.001$). These results show that semantic decomposition broadens the effective query vocabulary by expressing group concepts through atomic anatomy labels that the segmentation backend can resolve more reliably.

To determine whether this benefit depends on the segmentation backend, we reused the GPT-5.6 Sol and Claude Opus 5 decompositions with SAT, BiomedParse, and SegVol. Decomposition improved every evaluated segmenter, as presented in Table~\ref{tab:l1_segmenter_general}. 
Because the decomposition strategy communicates through atomic anatomy labels rather than model-specific features, it is not restricted to VoxTell. Future text-prompted segmentation models can replace the current backend and benefit from the same protocol. 

\begin{table}[t]
  \centering
  \caption{Decomposition of group-anatomy queries across segmentation models.}
  \label{tab:l1_segmenter_general}
  \setlength{\tabcolsep}{4pt}
  \newcommand{\dup}[1]{\,{\scriptsize(+#1)}}
  \resizebox{\columnwidth}{!}{%
  \begin{tabular}{@{}lllll@{}}
    \toprule
    Prompting & SAT & BiomedParse & SegVol & VoxTell \\
    \midrule
    Direct group prompt
      & 17.19 & 25.00 & 11.07 & 63.36 \\
    GPT-5.6 Sol
      & \textbf{73.11}\dup{55.92} & \textbf{58.26}\dup{33.26} & \textbf{35.30}\dup{24.23} & 86.44\dup{23.09} \\
    Claude Opus 5
      & 72.45\dup{55.27} & 57.94\dup{32.95} & 35.25\dup{24.17} & \textbf{86.76}\dup{23.40} \\
    \bottomrule
  \end{tabular}%
  }

  \vspace{2pt}
  \parbox{\columnwidth}{\footnotesize
  Each value is the mean DSC across the 13 general queries listed in Table~\ref{tab:l1_llm_general}. Parentheses indicate gains over direct prompting in DSC points.}
\end{table}

\subsection{Effectiveness of Oversegmentation Trimming}
\label{sec:exp-3}
\subsubsection{Trimming Method Comparison}

Negative prompts are commonly used to remove false-positive regions with spatially promptable segmentation models~\cite{wang2025sam,isensee2025nninteractive,jiang2026ibisagent,liu2026medsam}. We compared T3 with four alternatives. One used nnInteractive~\cite{isensee2025nninteractive} with a single negative scribble. The other three used iterative negative clicks with nnInteractive, SAM-Med3D~\cite{wang2025sam}, or VISTA3D. All methods used the same T2 masks from Section~\ref{sec:exp-comparison} as the starting point for identifying false positives. We included only masks for which at least one sampled T3 marker fell outside the ground-truth mask. The nnInteractive scribble baseline received all such markers in one interaction. For the iterative baselines, we placed one negative click per turn at the voxel deepest inside the largest false-positive component. Because VISTA3D does not accept an input mask, it also received a positive click at the center of the true-positive region, a potential advantage.
 
\begin{figure}[t]
  \centering
  \includegraphics[width=0.8\columnwidth]{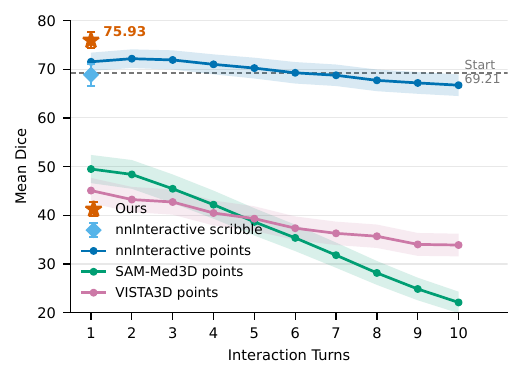}
  \caption{Mean DSC by interaction turn for oversegmentation trimming methods evaluated on the same starting masks ($n=477$). T3 and the nnInteractive scribble use one turn. Iterative point baselines have at most ten turns. Bands and error bars show 95\% confidence intervals, and the dashed line marks the initial mean DSC.}
  \label{fig:overseg_trimming_comparison}
\end{figure}

As shown in Fig.~\ref{fig:overseg_trimming_comparison}, T3 achieved the highest mean DSC among the fixed interaction protocols, increasing the score from 69.21 to 75.93 in a single operation ($+6.72$, $p<0.001$). Given the same spatial prompts, the nnInteractive scribble baseline reduced mean DSC to 68.86. With iterative negative clicks, the mean DSC of nnInteractive peaked at 72.17 after the second point, 3.76 points below T3 ($p<0.001$), and then declined to 66.72 after ten points. Mean DSC for SAM-Med3D fell to 49.49 after the first point and to 22.10 after ten, while that for VISTA3D fell to 45.08 after the first point and to 33.88 after ten. One possible explanation is that these models predict the entire region again after each click. Consequently, clicks intended to remove false positives can also remove large portions of correctly segmented tissue. In addition, the best number of turns varied across masks and cannot be readily identified in practice.

T3 removes the selected cells in a single deterministic operation and leaves the rest of the mask unchanged. Users and agents can therefore anticipate the extent of the edit from the selected markers.
We chose 20 markers to balance trimming granularity and marker legibility (Supplementary Section~S5).

\subsubsection{Agent-Selected Trimming from Semantic Instructions}\label{sec:exp-3-2}
The preceding experiment and the comparison in Section~\ref{sec:exp-comparison} used ground truth to select T3 markers. We next evaluated whether an agent could select markers from a natural-language instruction. To simulate a user familiar with the intended anatomical extent, GPT-5.6 Sol inspected an overlay of the predicted and reference masks. It generated instructions such as ``Trim the right common iliac artery at its distal bifurcation.'' A separate GPT-5.6 Sol session received only the instruction and multiple views of the mask with numbered markers. It had access to neither the reference mask nor the oracle marker selection. The agent selected markers, and T3 removed the corresponding cells. We then scored the trimmed mask against the reference. We applied this protocol to T2 masks for six anatomies with recognizable 3D geometry (Section~\ref{sec:exp-comparison}).

As presented in Table~\ref{tab:l3_semantic_examples}, agent-selected trimming improved DSC in 97 of 128 instances and raised the mean from 71.34 to 78.45, recovering 63\% of the gain achieved by oracle selection on the same markers ($+7.11$ versus $+11.22$). Gains were largest for branching arteries, whose unwanted segments are anatomically describable, and smallest where the excess lay along an ambiguous boundary. For the pulmonary artery trunk, the agent removed too much tissue and reduced DSC by 2.38 points. User-specified markers therefore remain the primary interface when the intended region is ambiguous. Section~\ref{sec:exp-usecases} further presents agent-selected trimming within complete workflows, where the agents trimmed vessels to the extent each task required.

\begin{table}[t]
  \centering
  \caption{Agent-selected trimming with natural-language instructions.}
  \label{tab:l3_semantic_examples}
  \footnotesize
  \setlength{\tabcolsep}{2.5pt}
  \renewcommand{\arraystretch}{1.12}
  \newcommand{\dimp}[1]{\,{\scriptsize(#1)}}
  \begin{tabular*}{\columnwidth}{@{\extracolsep{\fill}}lrrrrr@{}}
    \toprule
    Anatomy & $n$ & Orig. & Agent & Oracle & Impr. \\
    \midrule
    RCIA & 20 & 52.70 & 77.44\dimp{$+$24.75} & 86.28\dimp{$+$33.58} & 95\% \\
    LRA  & 20 & 61.48 & 74.51\dimp{$+$13.02} & 77.93\dimp{$+$16.45} & 90\% \\
    CA   & 16 & 52.53 & 62.02\dimp{$+$9.49}  & 67.26\dimp{$+$14.73} & 88\% \\
    LEIA & 17 & 82.94 & 84.73\dimp{$+$1.79}  & 86.96\dimp{$+$4.02}  & 65\% \\
    LA   & 30 & 87.91 & 88.99\dimp{$+$1.08}  & 90.66\dimp{$+$2.75}  & 70\% \\
    PA   & 25 & 78.41 & 76.03\dimp{$-$2.38}  & 80.40\dimp{$+$1.99}  & 56\% \\
    \midrule
    All  & 128 & 71.34 & 78.45\dimp{$+$7.11} & 82.57\dimp{$+$11.22} & 76\% \\
    \bottomrule
  \end{tabular*}
  \par\vspace{3pt}
  \begin{minipage}{\columnwidth}
    \footnotesize
    RCIA: right common iliac artery; LRA: left renal artery; CA: celiac artery; LEIA: left external iliac artery; LA: left atrium; PA: pulmonary artery trunk; Impr.: fraction of instances in which agent selection increased DSC.
  \end{minipage}
\end{table}

\subsection{Effectiveness of Undersegmentation Filling}
\label{sec:exp-4}
Section~\ref{sec:exp-comparison} showed that applying T4 after T2 increased mean DSC by 2.13 points on Pediatric-CT-SEG and 1.52 points on MM-WHS ($p<0.001$). Here, we evaluated whether fine-tuned nnInteractive could recover missing anatomy more effectively than alternative methods in a single call. We scored its prediction directly, without applying the union in Eq.~\eqref{union operation}.

To control the extent of missing anatomy and measure recovery against a known reference, we generated undersegmented masks by corrupting ground-truth masks using Algorithm~\ref{alg:corrupt}. We compared the fine-tuned model with pretrained nnInteractive and four training-free baselines: binary hole filling, dilation, morphological
closing~\cite{haralick1987image,vincent1993morphological}, and
confidence-connected region growing implemented with
SimpleITK~\cite{johnson2016itk}. The evaluation used the five datasets discussed in Section~\ref{sec:exp-comparison}.

We selected the closing radius using a subset of 161 evaluation masks stratified by dataset, target volume, and corruption severity. Among the tested radii of \(\{0.5,1,2,3,4,6,8,12,16,20,24,32,40,48\}\) mm, \(16\) mm produced the greatest mean DSC improvement. We subsequently fixed this radius for evaluation on the full cohort. We evaluated region-growing multipliers of \(\{0.5,1,1.5,2,2.5,3,4\}\) standard deviations on the same subset, and 0.5 performed best. We evaluated dilation at radii of \(\{4,6,8,12,16,20,24,32\}\) mm on the full benchmark, with 4 mm yielding the highest mean DSC. Hole filling had no tunable parameter.

As shown in Table~\ref{tab:l4_undersegmentation}, fine-tuned nnInteractive achieved the largest improvement in mean DSC, gaining 41.24 points ($p<0.001$), whereas pretrained nnInteractive reduced mean DSC by 18.95 points. Its predictions frequently flooded the patch boundary, repeatedly triggering nnInteractive's automatic zoom up to its fourfold limit.
Morphological closing ranked second, with a mean gain 7.74 points below that of fine-tuned nnInteractive ($p<0.001$). Dilation produced a smaller gain, whereas hole filling was effectively neutral and region growing reduced performance. 

Fine-tuned nnInteractive achieved the strongest recovery through a single refinement call using prompts automatically extracted from the input mask, thereby avoiding case-specific parameter tuning and repeated corrective interactions. These results support T4 as an agent-facing filling tool.

\begin{table}[t]
  \centering
  \caption{Undersegmentation recovery from synthetically corrupted masks.}
  \label{tab:l4_undersegmentation}
  \footnotesize
  \setlength{\tabcolsep}{2.5pt}
  \renewcommand{\arraystretch}{1.12}
  \begin{tabular*}{\columnwidth}{@{\extracolsep{\fill}}lcrr@{}}
    \toprule
    Method & Setting & Output DSC & $\Delta$DSC \\
    \midrule
    nnInteractive, pretrained & 20 points & 26.58 & $-18.95$ \\
    Morphological closing     & 16 mm     & 79.03 & $+33.51$ \\
    Dilation                  & 4 mm      & 57.26 & $+11.74$ \\
    Hole filling              & --        & 45.53 & $+0.01$ \\
    Region growing            & 0.5       & 38.35 & $-7.17$ \\
    \textbf{nnInteractive, fine-tuned}        & 20 points & \textbf{86.77} & \textbf{+41.24} \\
    \bottomrule
  \end{tabular*}
  \par\vspace{3pt}
  \begin{minipage}{\columnwidth}
    \scriptsize
    The setting column reports the number of spatial points for
    nnInteractive-based methods, the physical radius for morphological closing
    and dilation, and the image-intensity standard-deviation multiplier for
    region growing. Bold indicates the highest output DSC and improvement. Changes are calculated before rounding.
  \end{minipage}
\end{table}

\vspace{-8pt}
\begin{figure*}[t]
  \centering
  \includegraphics[width=\textwidth]{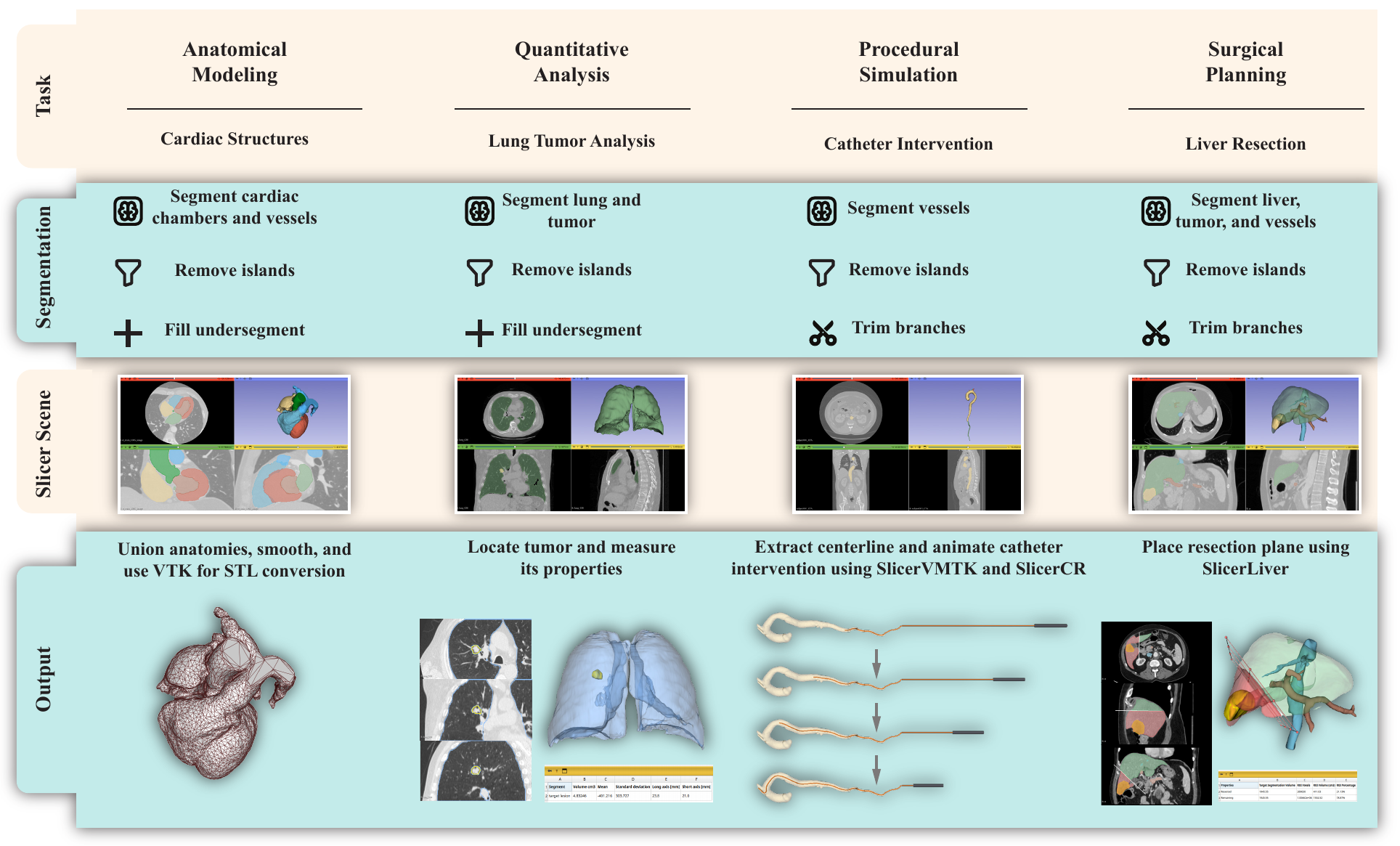}
  \caption{Slicer use cases built on the proposed SlicerAgentKit architecture. Each column shows a task, the segmentation steps it uses, the resulting Slicer scene, and the task output.}
  \label{fig:slicer_use_cases}
\end{figure*}

\begin{table*}[t]
  \centering
  \caption{Tool use and verified outcomes of the agent-executed workflows.}
  \label{tab:workflow_tools}
  \footnotesize
  \setlength{\tabcolsep}{3.75pt}
  \renewcommand{\arraystretch}{1.15}
  \begin{tabular*}{\textwidth}{@{\extracolsep{\fill}}l>{\raggedright\arraybackslash}p{0.17\textwidth}rrrrr>{\raggedright\arraybackslash}p{0.20\textwidth}r@{}}
    \toprule
    Task & Target anatomy & T1 & T2 & T3 & T4 & Other & Verification & Pass \\
    \midrule
    Heart STL export & LA, RA, LV, RV, LVM, AA, PA$\dagger$
      & 21/1/1 & 349/0/0 & -- & 165/0/0 & 473/0/0 & Anatomical completeness, single shell, valid STL & 20/20 \\
    Lung tumor assessment & Lungs, lung tumor
      & 20/0/0 & 83/0/0 & -- & 21/0/0 & 1106/20/18 & Lesion localization, axis measurement, lesion display & 20/20 \\
    Catheter navigation & Left iliac artery, aorta, aortic arch branches
      & 21/1/1 & 177/0/0 & 38/0/0 & -- & 1258/9/7 & Route endpoints, intraluminal path, catheter at target & 20/20 \\
    Liver resection planning & Liver, liver tumor, portal vein, hepatic veins, IVC
      & 23/2/2 & 358/3/3 & 68/0/0 & -- & 1574/33/28 & Tumor resection, portal trunk preservation, volumetry & 20/20 \\
    \bottomrule
  \end{tabular*}

  \par\vspace{4pt}
  \parbox{\textwidth}{\footnotesize
Each tool or action entry lists total calls, failed calls, and recovered failures, in that order. A failure counts as recovered if the same action later succeeds in that run. T3 includes marker sampling and trimming. Counts exclude automatic catheter animation updates. Supplementary Section~S6 gives the verification criteria and process metrics.
$\dagger$LA and RA denote the left and right atria, LV and RV the left and right ventricles, LVM the left ventricular myocardium, AA the ascending aorta, and PA the pulmonary artery. IVC denotes the inferior vena cava.}
\end{table*}

\subsection{Downstream Task Completion of Agent-Executed Workflows}
\label{sec:exp-usecases}
To assess the portability and extensibility of agent-executed workflows across LLM agent frameworks, we developed four end-to-end workflows that integrate segmentation and refinement with specialized downstream operations in 3D Slicer (Fig.~\ref{fig:slicer_use_cases}). These workflows cover heart model export for 3D reconstruction, lung tumor assessment, catheter insertion simulation along an endovascular route, and liver resection planning. Each workflow is defined by a task skill file that composes the registered actions with existing Slicer modules and extensions, including SlicerVMTK~\cite{vmtk_slicerextension_vmtk}, SlicerCR~\cite{ai2026slicercr}, and SlicerLiver~\cite{meng2025slicer}. Given a natural-language request and a CT volume, the agent follows the skill to segment the target anatomy with T1 and clean each mask with T2. It then applies T3 or T4 as needed before producing the task output in Slicer. For example, T3 can remove a side branch from the access artery or trim the portal vein to its trunk.
Supplementary Section~S6 details each workflow.

Four agent frameworks executed the same workflows: Claude Code (Claude Opus 5), Codex CLI (GPT-5.6 Sol), OpenClaw (GPT-5.6 Sol), and Antigravity CLI (Gemini 3.8 Flash). We selected five cases per task from public datasets. Each agent ran every case in a fresh, isolated session, yielding 80 runs. The agent received only the request, the image, and the skills. Reference annotations remained hidden and were used afterward by a task-specific checker, and a run passed only when all of its criteria held.

As shown in Table~\ref{tab:workflow_tools}, all 80 runs passed. 
The agents sampled T3 markers in all 40 catheter navigation and liver resection runs. They applied trimming in 11 of 20 catheter runs and all 20 liver runs. Supplementary Section~S6 reports the task-specific measurements. The checkers confirmed that the catheter routes remained within the specified vessel tolerance and that the planned resections preserved the portal trunk. Of the 1,344 tool calls, 7 failed. The agents successfully retried all 7 within the same run. No T3 or T4 calls failed. Of the 5,755 agent-initiated bridge actions, 1.2\% initially failed. Subsequent attempts resolved 87\% of these failures. Mean run times ranged from 5.7 to 13.9 minutes across frameworks (Supplementary Section~S6).
These results demonstrate that SlicerAgentKit supports interchangeable agent frameworks and reusable workflows across diverse downstream tasks.

These runs required no human interaction, with the agent coordinating the segmentation, refinement, and task decisions. In practice, the workflows can pause where expert judgment matters while the agent handles the repetitive segmentation, measurement, and export steps. By composing registered actions with existing Slicer modules and extensions in a skill file, users can define workflows that remain usable across different LLM agents.

\section{Discussion}

We introduced four tools for LLM agents to generate initial 3D segmentations, remove islands, trim excess regions, and fill missing regions. SlicerAgentKit integrates these tools with 3D Slicer through a local bridge, allowing external agents to orchestrate registered actions while users retain access to the same imaging environment. The four agent frameworks executed the same skills across the use cases, illustrating the portability of the workflows.

An important consideration in applying general-purpose LLM agents to biomedical imaging is the alignment between agent capabilities and domain-specific operations. Many existing imaging tools were designed for human interaction and rely on spatial localization, visual interpretation, and iterative manipulation that remain challenging for LLM agents. A recent benchmark reports that agents operating 3D Slicer struggle to manage viewer states and verify intermediate outputs, even when additional image-analysis tools are available~\cite{shen2026medopenclaw}. These challenges motivated us to reconsider how segmentation operations are represented and executed. T3 converts continuous spatial manipulation into discrete marker selection, while T4 encodes the spatial extent of an existing segmentation into a point-cloud prompt for single-pass refinement. Both designs reduce the demands on agent reasoning and interaction while retaining the specialized capabilities required for biomedical image processing.

The development of domain-specific tools complements advances in LLM reasoning, planning, and agent orchestration. Improvements in general-purpose agents can enhance their ability to interpret anatomical context, select appropriate operations, and assess intermediate results, while the underlying imaging operations remain independently accessible and extensible. By allowing the agent and its orchestration strategy to evolve independently of the imaging environment, SlicerAgentKit provides a means of incorporating these advances. This separation also allows users to choose agent frameworks according to their computational resources, deployment requirements, and task preferences.

The degree of autonomy achievable within this framework depends on both the capabilities of the underlying agent and the specificity of the task. In general-purpose segmentation, the desired anatomical extent and the appropriate refinement sequence can vary considerably with downstream objectives. Task-specific skills can reduce this ambiguity by supplying anatomical context, procedural knowledge, and explicit workflow objectives. With these task-specific skills, four agent frameworks completed all 80 runs across the four use cases without human intervention. For less constrained tasks, users can provide corrective instructions or directly refine the results through Slicer's existing tools. Future work will investigate how richer domain-specific skills and advances in general-purpose agents can jointly extend autonomous execution to a broader range of biomedical imaging workflows while preserving opportunities for expert intervention.

\section{Conclusion}

We presented SlicerAgentKit, an extensible toolkit that integrates agent-assisted 3D segmentation and refinement with downstream workflows in 3D Slicer. The four tools cover the main stages of segmentation, from interpreting user requests and generating initial masks to removing disconnected artifacts, trimming excess regions, and filling missing parts. By adapting these operations to the capabilities of LLM agents, we simplify spatially demanding refinement tasks. The external agent interface enabled workflow reuse across four LLM agent frameworks, extending agent-assisted segmentation to downstream modeling, analysis, simulation, and planning tasks. Our results demonstrate how domain-specific tools and reusable skills can enable autonomous execution of biomedical imaging workflows and provide a foundation for incorporating future advances in general-purpose agents.

\IEEEtriggeratref{39} %
\bibliographystyle{IEEEtran}
\bibliography{ref}

\vfill

\onecolumn


\section*{Supplementary material}

# Supplementary Material

## S1 nnInteractive fine-tuning datasets

T4 uses a version of nnInteractive fine-tuned on 19 public computed tomography (CT) and magnetic resonance imaging (MRI) datasets (Table S1). None of the five datasets used to evaluate the segmentation tools was used for fine-tuning.

TABLE S1
Overview of nnInteractive fine-tuning datasets.

| # | Dataset | Images | Classes | Modality | Target | Link |
| --- | --- | --- | --- | --- | --- | --- |
| 1 | ImageCHD | 110 | 7 | CT | Heart, great vessels | https://www.kaggle.com/datasets/xiaoweixumedicalai/imagechd |
| 2 | M&Ms (MMs) | 300 | 3 | MRI | LV, myocardium, RV | https://www.ub.edu/mnms |
| 3 | ACDC | 200 | 3 | MRI | LV, myocardium, RV | https://www.creatis.insa-lyon.fr/Challenge/acdc |
| 4 | Parse2022 | 100 | 1 | CT | Pulmonary artery | https://parse2022.grand-challenge.org/Parse2022 |
| 5 | AMOS22 (Tr+Va) | 360 | 15 | CT, MRI | Abdominal organs | https://zenodo.org/record/7155725 |
| 6 | KiTS23 | 489 | 3 | CT | Kidney, tumor, cyst | https://github.com/neheller/kits23 |
| 7 | MSD Task01 BrainTumour | 484 | 3 | MRI | Glioma subregions | http://medicaldecathlon.com |
| 8 | MSD Task02 Heart | 20 | 1 | MRI | Left atrium | http://medicaldecathlon.com |
| 9 | MSD Task03 Liver | 131 | 2 | CT | Liver, liver tumor | http://medicaldecathlon.com |
| 10 | MSD Task04 Hippocampus | 260 | 2 | MRI | Hippocampus head, body | http://medicaldecathlon.com |
| 11 | MSD Task05 Prostate | 32 | 3 | MRI | Prostate zones | http://medicaldecathlon.com |
| 12 | MSD Task06 Lung | 63 | 1 | CT | Lung cancer | http://medicaldecathlon.com |
| 13 | MSD Task07 Pancreas | 281 | 2 | CT | Pancreas, pancreatic tumor | http://medicaldecathlon.com |
| 14 | MSD Task08 HepaticVessel | 303 | 2 | CT | Hepatic vessel, tumor | http://medicaldecathlon.com |
| 15 | MSD Task09 Spleen | 41 | 1 | CT | Spleen | http://medicaldecathlon.com |
| 16 | MSD Task10 Colon | 126 | 1 | CT | Colon cancer | http://medicaldecathlon.com |
| 17 | HaN-Seg | 42 | 30 | CT, MRI | Head and neck OARs | https://zenodo.org/records/7442914 |
| 18 | TotalSegmentator MRI | 616 | 50 | MRI | Whole-body structures | https://zenodo.org/records/14710732 |
| 19 | TotalSegmentator CT v2 | 1228 | 120 | CT | Whole-body structures | https://zenodo.org/records/10047292 |

## S2 Island-removal (T2) prompt

This prompt drives the T2 island-removal agent, which chooses how many of the largest connected components to keep in each mask. We used this prompt in the segment generation and refinement experiment in the main text. The agent was GPT-5.6 Sol with medium reasoning effort.

**System prompt: island-removal judge (T2)**

```
You are a segmentation assistant.
You see an initial mask for a named anatomy that has more than one
26-connected island. Choose how many of the largest islands to keep.
Image: opaque premise mask plus QC (n_islands, top island sizes,
largest-first).
You never invent Dice or other external scores. Use the named anatomy,
the image, and QC (n_islands, top island sizes, 26-connected).
Your only tool is: keep the N largest 26-connected islands and drop
the rest. Cases with a single island are not shown to you.
1. N is a positive integer, at most the reported n_islands.
   1 or 2 is the usual choice.
2. Prefer N=1 when the named anatomy is a single connected object
   and extra islands are false-positive debris.
3. Prefer N=2 when either:
   - the named anatomy is paired / bilateral (two legitimate
     bodies such as lungs, basal ganglia, kidneys), or
   - one object is split into two by the image field of view
     (a vessel like aorta or organ that enters and leaves the volume, or
     is cropped at the image bounds).
4. Choose N>2 only if the anatomy plus QC clearly show more than
   two legitimate bodies (e.g. bones).
```

```
5. If n_islands is already the right count, set keep_n to that
   count (no islands dropped).
Output JSON only (no markdown fences):
{"keep_n":<int>, "rationale":"<short>"}
```

# S3 Evaluation of group-anatomy query decomposition

We evaluated T1 by comparing direct prompting with decomposition by a large language model (LLM). For each decomposed query, we combined the predicted masks for the individual concepts by taking their union.

## S3.1 Query synthesis and curation

We constructed reference masks for anatomical groups from existing annotations. For each dataset, we asked an LLM to propose anatomical groups comprising at least two native labels. The union of the corresponding masks served as the reference for each query.

Each synthesis call received the metadata of one dataset: its identifier, modality, description, anatomical scope, and native labels. The system prompt requested established collective terms for structures that clinicians refer to as a group (e.g., “biventricular cavities” rather than “left and right ventricles”). We used GPT-5.6 Sol with high reasoning effort to generate the queries listed in Table S2.

**System prompt: group-query synthesis**

```
You synthesize ACCURATE group anatomies for one medical imaging dataset.
You are given:
- dataset metadata: id, modality, description, scope, labels
Your job:
Propose clinically natural GROUP / composite anatomies that each combine TWO OR
MORE of the provided labels. For every group, also list alternative labels that
name the same composite.
RULES (all must hold):
1. Every label must be fully self-contained and unambiguous across
   datasets.
2. Labels must be uniquely identifiable even when used across multiple different
   dataset contexts.
3. Every label must be clinically accurate and actually used in medical
   contexts.
4. Avoid artificially creating diversity by using uncommon or imprecise
   terminology.
5. Prefer established collective anatomical terms over concatenative compounds.
   Do not form labels by mechanically joining constituents with coordinators
   ("and", "with", "plus") or by counting them (e.g. reject "left and right
   ventricles", "two heart ventricles"; prefer "biventricular cavities" when
   that is the standard clinical name).
6. Only include terms that medical professionals would recognize and use.
7. Maintain anatomical precision -- alternatives must refer to the exact same
   structure set (same inclusions and exclusions).
CONSTRAINTS:
- Every anatomy in a group must be copied verbatim from the provided labels.
- Each group must contain >=2 labels.
- Prefer composites that clinicians actually name as one unit (e.g. heart chambers).
- Do not invent labels outside the provided list as constituents.
- Do not force coverage of every possible combination -- sample meaningful ones.
- Output ONLY JSON. No commentary.
OUTPUT SCHEMA:
{
  "groups": [
    {
      "group_label": "<preferred clinical name for this composite>",
      "anatomies": ["<label>", "<label>", "..."],
      "alternatives": ["<other clinical name>", "..."]
    }
  ]
}
Notes:
- `alternatives` may be empty if no other standard name exists.
- If no coherent groups exist, return `"groups": []`.
```

Table S2 lists the exact query strings, their reference constituents, and the number of scans evaluated per query. Constituents define the benchmark target and need not match the vocabulary labels emitted by the agent. We classified a query as bilateral if it named the left and right instances of one structure (its text began with “bilateral”). We classified all other queries as general. “Bilateral kidneys” and “bilateral adrenal glands” occur in both BTCV and Pediatric-CT-SEG and are counted as one query each, with their scans pooled. The synthesis therefore yielded 23 distinct queries (10 bilateral, 13 general).

TABLE S2
Synthesized group queries. B: bilateral; G: general.

| ID | Dataset | Query | Reference constituents | Scans |
| --- | --- | --- | --- | ---: |
| 1 | MM-WHS | cardiac chamber blood cavities (G) | left atrium blood cavity; left ventricle blood cavity; right atrium blood cavity; right ventricle blood cavity | 40 |
| 2 | MM-WHS | atrial blood cavities (G) | left atrium blood cavity; right atrium blood cavity | 40 |
| 3 | MM-WHS | ventricular blood cavities (G) | left ventricle blood cavity; right ventricle blood cavity | 40 |
| 4 | MM-WHS | left-sided cardiac chamber blood cavities (G) | left atrium blood cavity; left ventricle blood cavity | 40 |
| 5 | MM-WHS | right-sided cardiac chamber blood cavities (G) | right atrium blood cavity; right ventricle blood cavity | 40 |
| 6 | MM-WHS | left ventricular substructures (G) | myocardium of the left ventricle; left ventricle blood cavity | 40 |
| 7 | MM-WHS | proximal great arterial trunks (G) | ascending aorta; pulmonary artery (trunk) | 40 |
| 8 | BTCV | esophagogastric tract (G) | esophagus; stomach | 30 |
| 9 | BTCV | Two abdominal great vessels (G) | aorta; inferior vena cava | 30 |
| 10 | BTCV | hepatosplenic organs (G) | liver; spleen | 30 |
| 11 | BTCV | upper abdominal solid organs (G) | spleen; right kidney; left kidney; liver; pancreas; right adrenal gland; left adrenal gland | 30 |
| 12 | AortaSeg24 | supra-aortic trunks (G) | innominate artery; left common carotid artery; left subclavian artery | 20 |
| 13 | AortaSeg24 | aorta (G) | aorta zones 0–9 | 20 |
| 14 | AortaSeg24 | bilateral renal arteries (B) | left renal artery; right renal artery | 20 |
| 15 | AortaSeg24 | bilateral common iliac arteries (B) | left common iliac artery; right common iliac artery | 20 |
| 16 | AortaSeg24 | bilateral external iliac arteries (B) | left external iliac artery; right external iliac artery | 20 |
| 17 | AortaSeg24 | bilateral internal iliac arteries (B) | left internal iliac artery; right internal iliac artery | 20 |
| 18 | PDDCA | bilateral optic nerves (B) | optic nerve left; optic nerve right | 20 |
| 19 | PDDCA | bilateral parotid glands (B) | parotid left; parotid right | 20 |
| 20 | PDDCA | bilateral submandibular glands (B) | submandibular gland left; submandibular gland right | 20 |
| 21 | BTCV; Pediatric-CT-SEG | bilateral kidneys (B) | left kidney; right kidney | 30+20 |
| 22 | BTCV; Pediatric-CT-SEG | bilateral adrenal glands (B) | left adrenal gland; right adrenal gland | 30+20 |
| 23 | Pediatric-CT-SEG | bilateral lungs (B) | left lung; right lung | 20 |

## S3.2 Decomposition and segmentation

All eight LLMs used the system prompt below with the same tool and settings. The prompt gives the agent the top-level regions of the vocabulary ontology and one tool, `query_anatomy_graph`, which returns the subtree of a node with its children and cross-region links. The agent emits a disjoint set of concepts copied verbatim from the tool results. We segmented each concept separately and took the union of the resulting masks. We scored each output against the union of the reference masks listed in Table S2. We computed the Dice similarity coefficient (DSC) for each query–scan pair, averaged the scores over scans for each query, and then averaged the query means. For queries 21 and 22, we pooled scans from both datasets.

**System prompt: group-anatomy decomposition (T1)**

```
You are a segmentation assistant that you will recieve user query and you will need to
to decompose it into the individual anatomies.
Context:
- You are given top-level AVAILABLE REGIONS first.
- You MUST call query_anatomy_graph(query) to fetch parent path(s), child subtrees, and
  ~cross-region edges before proposing concepts you have not already retrieved.
- Tool results return nested JSON: each node has ``label`` and optional ``children``
  (parent->child) plus optional ``cross`` links to other regions. Use that hierarchy to
  decompose user query.
Workflow:
1) Search anatomy tree:
   a) Select the provided top-level region that is most likely to contain the concepts you
need.
   b) Call query_anatomy_graph on this top-level region and review the returned tree:
    - Nodes / children: which concepts fall under the user's inquiry.
    - cross links: whether linked cross-region anatomies also apply.
   Only one call on a high-level parent over many child calls -- the parent subtree
already
   includes descendants.
   If your previous call did not retrieve all the concepts you need,
   refer to the edge connections and call new top-level regions to retrieve the missing
concepts.
2) Emit the final concept set:
   {"action": "emit", "concepts": ["<verbatim concept>", "..."]}
Rules:
- Do not invent concepts. Copy labels verbatim from tool results (not ~synonym lines).
- When not calling a tool, output JSON only (no markdown).
- Emit a disjoint cover. Do not list a node together with an ancestor or descendant of
  that node: children anatomies (laterality, zones, named segments) compose the parent
  so you can omit the wrapping parent.
  Do not reproduce the same structure at a coarser and a finer level just for
completeness.
```

# S4 Intersection over union on Pediatric-CT-SEG

Table S3 reports intersection over union (IoU) on a 0–100 scale for the methods evaluated on Pediatric-CT-SEG in the main text.

TABLE S3
Per-anatomy IoU on Pediatric-CT-SEG.

| Method | Heart | Liver | Spleen | Panc. | Stom. | GB | Duod. | Esoph. | SC | L-Kid. | R-Kid. | L-Lung | R-Lung | L-Adr. | R-Adr. | Mean |
|---|---|---|---|---|---|---|---|---|---|---|---|---|---|---|---|---|
| *Segmentation foundation models* | | | | | | | | | | | | | | | | |
| TotalSegmentator | 73.58 | 91.59 | 82.85 | 62.04 | **75.86** | 65.30 | 33.71 | 48.49 | 58.14 | 89.23 | 88.27 | 87.85 | 87.11 | 19.52 | 26.56 | 66.01 |
| VISTA3D | 73.28 | 91.20 | 85.33 | 62.66 | 74.45 | 70.53 | 36.46 | 46.25 | 56.82 | 86.45 | 85.28 | 87.50 | 85.75 | 20.35 | 25.99 | 65.89 |
| SegVol | 0.00 | 91.65 | 86.21 | 60.48 | 64.66 | 47.23 | 35.05 | 43.90 | 0.04 | 76.84 | 83.66 | 87.28 | 83.20 | 21.92 | 27.99 | 54.01 |
| BiomedParse v2 | 75.25 | **93.08** | 87.97 | 64.60 | 72.23 | 71.30 | 39.38 | 52.50 | 0.00 | 91.51 | 90.63 | 46.44 | 33.72 | 19.35 | 14.99 | 56.86 |
| SAT | **80.19** | 91.75 | 84.96 | 62.24 | 49.37 | 72.77 | 41.65 | 49.94 | 62.85 | 88.76 | 88.13 | 84.43 | 85.36 | 24.36 | 27.72 | 66.30 |
| *LLM-enabled segmentation agents* | | | | | | | | | | | | | | | | |
| Citrus-V[†] | 49.81 | 84.59 | 74.12 | 30.93 | 38.47 | 48.89 | 10.13 | 11.62 | 0.40 | 49.61 | 70.31 | 1.83 | 47.41 | 7.64 | 16.34 | 36.14 |
| UniBiomed[†] | 18.61 | 87.64 | 63.10 | 34.04 | 37.10 | 64.40 | 23.12 | 28.54 | 0.13 | 62.25 | 61.34 | 9.54 | 2.37 | 17.11 | 9.34 | 34.58 |
| IBISAgent[†] | 41.38 | 54.54 | 9.84 | 2.43 | 11.53 | 0.23 | 1.51 | 1.00 | 5.32 | 28.25 | 32.32 | 43.42 | 49.68 | 0.27 | 0.01 | 18.78 |
| MedSAM-Agent[†] | 42.73 | 64.81 | 56.86 | 19.10 | 47.80 | 42.72 | 13.16 | 22.75 | 0.02 | 74.54 | 78.40 | 48.16 | 49.85 | 20.87 | 15.91 | 39.85 |
| **Ours** | | | | | | | | | | | | | | | | |
| T1 (VoxTell) | 41.47 | 91.03 | 84.87 | 64.14 | 64.63 | 71.27 | 43.82 | 51.40 | 75.54 | 88.50 | 87.90 | 88.41 | 88.91 | 25.48 | 30.65 | 66.53 |
| +T2 | 42.05 | 91.03 | 85.53 | 65.25 | 64.97 | 71.89 | 44.48 | 51.57 | 75.56 | 88.58 | 87.95 | 88.66 | 89.44 | 25.62 | 30.82 | 66.89 |
| +T2→T3[‡] | 41.76 | 91.03 | 87.70 | 67.50 | 68.44 | 72.27 | 46.76 | 52.57 | 76.05 | 89.53 | 89.95 | 87.61 | 90.36 | 32.68 | 37.72 | 68.80 |
| +T2→T4 | 52.77 | 92.25 | 87.94 | 66.94 | 68.99 | 73.72 | 49.00 | 54.57 | 76.44 | 90.67 | 88.95 | 89.08 | 89.69 | 27.06 | 32.79 | 69.39 |
| +T2→T3→T4[‡] | 52.44 | 92.25 | 90.87 | 70.43 | 75.06 | 74.40 | 52.26 | 56.47 | 77.60 | **91.99** | **91.89** | 90.50 | 91.60 | 36.43 | 41.47 | 72.38 |
| +T2→T4→T3[‡] | 52.60 | 92.06 | 90.51 | 69.99 | 73.80 | 74.31 | 52.03 | 55.85 | 77.74 | 91.51 | 91.41 | 88.83 | 89.01 | 35.07 | 41.15 | 71.72 |
| Best[‡] | 53.67 | 92.46 | **91.01** | **70.76** | 75.24 | **74.50** | **52.75** | **56.60** | **77.78** | **91.99** | **91.89** | **91.83** | **92.27** | **37.02** | **42.71** | **72.83** |

Panc.: pancreas; Stom.: stomach; GB: gallbladder; Duod.: duodenum; Esoph.: esophagus; SC: spinal canal; L-/R-Kid.: left/right kidney; L-/R-Lung: left/right lung; L-/R-Adr.: left/right adrenal gland. [†]We evaluated these 2D methods on axial slices containing ground-truth annotations. This restriction may favor them by excluding false positives on other slices. We evaluated the remaining methods on complete volumes. [‡]Oracle-assisted result. For each anatomy–case pair, *Best* selects the highest-Dice state among T2, T2→T3, T2→T4, T2→T3→T4, and T2→T4→T3. Gray shading marks the highest score among the 12 methods evaluated without oracle assistance. **Bold** indicates the highest score across all 16 methods.

# S5 Marker count and operation order in oversegmentation trimming

We evaluated how marker count affects T3 trimming before and after T4 across the five datasets. We used the T2 output as the starting mask, including unchanged masks when island removal was unnecessary. For each order, we placed $N \in \{10, 15, 20, 25, 30\}$ markers on the mask entering T3 using farthest-point sampling (FPS) followed by Lloyd relaxation. We removed the Voronoi cells of markers outside the ground-truth mask. This oracle selection isolates the effect of trimming from the agent's ability to identify unwanted regions. For both orders (T3→T4 and T4→T3), we measured the change in DSC relative to the mask entering T3. Each dataset included the same masks at every marker count. Masks with no markers outside the reference contributed zero change.

Mean DSC gains increased with the number of markers in both orders (Table S4). At $N = 20$, trimming improved DSC by 1.57 points before T4 and 3.43 points after T4, averaged equally across datasets. Increasing $N$ to 25 yielded an additional 0.09 and 0.30 points, respectively, calculated before rounding. Figure S1 shows the corresponding fractions of false-positive and true-positive voxels removed. We selected 20 markers to balance these modest gains against the legibility of the marker overlay.

TABLE S4
DSC gain from oracle-assisted T3 trimming by marker count and operation order. **Bold** indicates the larger gain at each $N$.

| | $N = 10$ | | $N = 15$ | | $N = 20$ | | $N = 25$ | | $N = 30$ | |
|---|---|---|---|---|---|---|---|---|---|---|
| Dataset | T3→T4 | T4→T3 | T3→T4 | T4→T3 | T3→T4 | T4→T3 | T3→T4 | T4→T3 | T3→T4 | T4→T3 |
| AortaSeg24 | +4.82 | +**8.95** | +5.11 | +**9.90** | +5.28 | +**10.36** | +5.35 | +**10.73** | +5.45 | +**11.05** |
| MM-WHS | −**0.48** | −0.68 | +0.35 | +**0.40** | +0.45 | +**0.70** | +0.67 | +**0.86** | +0.78 | +**0.99** |
| BTCV | +**0.08** | +0.05 | +0.14 | +**0.25** | +0.19 | +**0.42** | +0.23 | +**0.61** | +0.31 | +**0.72** |
| PDDCA | +0.04 | +**1.30** | +0.05 | +**2.58** | +0.08 | +**3.41** | +0.12 | +**3.91** | +0.13 | +**4.23** |
| Pediatric-CT-SEG | +1.32 | +**1.73** | +1.63 | +**2.06** | +1.87 | +**2.24** | +1.96 | +**2.56** | +2.07 | +**2.58** |
| Average | +1.15 | +**2.27** | +1.45 | +**3.04** | +1.57 | +**3.43** | +1.67 | +**3.73** | +1.75 | +**3.91** |

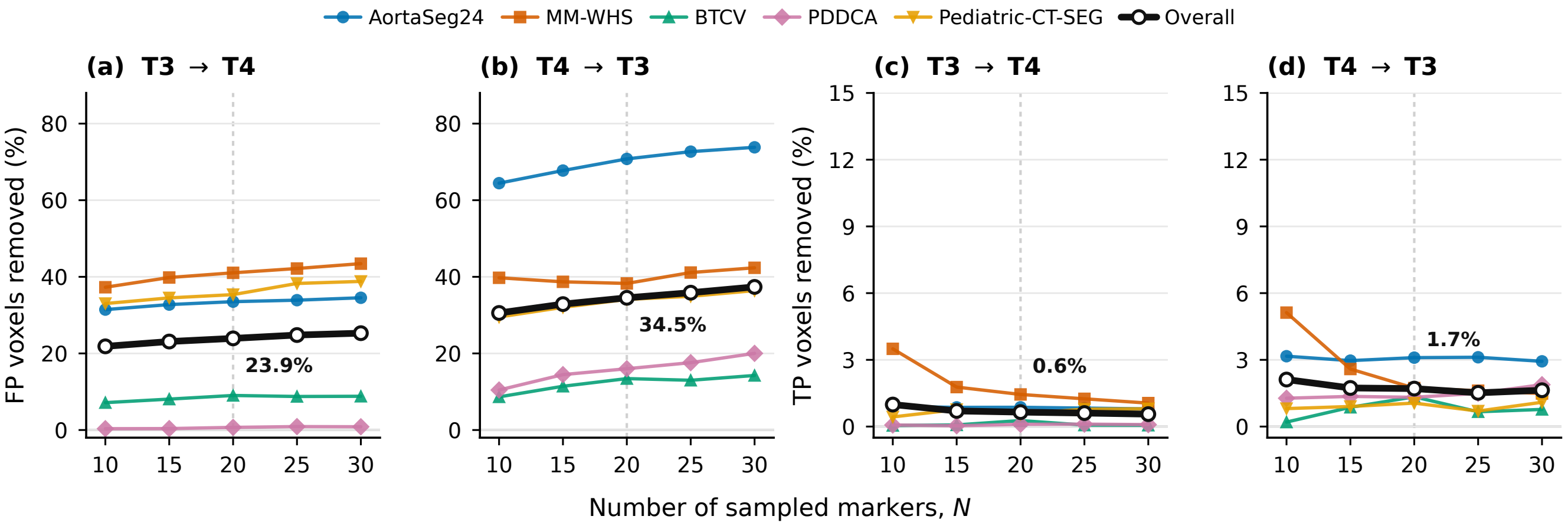


Fig. S1. Percentages of false-positive (a, b) and true-positive (c, d) voxels removed by T3. Overall is the unweighted mean of the five dataset percentages. Labels show this mean at $N = 20$.

# S6 Slicer use-case evaluation

We evaluated each workflow on five cases (Table S5). Each agent received only a natural-language request, the imaging data, and the skill files. We executed the runs sequentially in headless mode, using a sandbox with a fresh home directory for each run. A task-specific checker scored the saved output against all criteria in Table S6. A run passed only if it met every criterion. The checks assessed workflow completion and did not independently evaluate the underlying segmentation model.

## S6.1 Workflow procedures

Each skill file specifies how the agent combines registered actions to complete a workflow.

**Heart STL export.** The agent produces a printable heart model.

- T1 segments the four cardiac chambers, the left ventricular myocardium, the pulmonary artery trunk, and the ascending aorta. T2 removes detached islands, and the agent can use T4 to fill missing regions.
- The segments are merged into a single structure, which is smoothed and reduced to its largest connected component.
- The surface is exported as an STL file using VTK.

**Lung tumor assessment.** The agent locates and measures a lung tumor.

- T1 segments the lungs and the tumor. T2 retains both lungs and removes small disconnected artifacts. T4 fills missing lung regions. The tumor mask is then subtracted from the lung masks to prevent overlap.
- The largest lesion is located by its position within the lung, and its volume and density are computed with Segment Statistics in Slicer.
- The long and short axes are measured on the largest axial cross-section and reported in a statistics table, with all slice views centered on the lesion.

**Catheter navigation.** The agent prepares an endovascular access route and animates a catheter along it, as in fenestrated or branched endovascular aortic repair.

- T1 segments the access iliac artery, the aorta, and the three aortic arch branches; T2 removes islands. T3 samples markers on the access vessel. If a side branch needs to be removed, the agent selects the corresponding markers for trimming.
- The vessels are merged into a single lumen, and SlicerVMTK extracts the centerline from the access site to the requested target branch.
- SlicerCR renders a catheter with a handle and animates its insertion along the centerline.

**Liver resection planning.** The agent plans a planar resection with a safety margin.

- T1 segments the liver, the tumor, the portal vein, the inferior vena cava, and the hepatic veins; T2 removes islands. T3 trims the portal vein to its trunk, keeping the main stem and its first-order branches, with the agent selecting the markers to remove.
- SlicerLiver computes distance maps and places a resection plane; the agent checks that the tumor lies entirely on the resected side and that the portal and hepatic venous trunks remain uncut.
- Resection volumetry reports the resected and remaining liver volumes.

## S6.2 Cases and criteria

TABLE S5
Datasets and agents used for the Slicer workflows. Each agent processed five cases per workflow.

| Use case | Dataset | Agent (version, model) |
| --- | --- | --- |
| Heart STL export | MM-WHS (CT) | Claude Code 2.1.199 (Claude Opus 5) |
| Lung tumor assessment | MSD Task06 Lung | Codex CLI 0.161.0 (GPT-5.6 Sol) |
| Liver resection planning | 3D-IRCADb-01 | OpenClaw 2026.9.9 (GPT-5.6 Sol) |
| Catheter navigation | AortaSeg24 | Antigravity CLI 1.3.2 (Gemini 3.8 Flash) |

TABLE S6
Per-task success criteria.

| Use case | Criterion | Requirement |
| --- | --- | --- |
| Heart STL export | Complete | The exported STL, voxelized on the CT grid, has a DSC of at least 0.85 relative to the union of the seven reference structures. The surface encloses at least 80% of the voxels in each structure. |
| | One piece | The mesh is a single connected shell. |
| | Valid file | The STL file can be read, and the mesh is watertight and correctly oriented in image space. Mirrored exports fail. |
| Lung tumor assessment | Found | The reported tumor centroid lies inside a reference lesion or within 5 mm of one. |
| | Measured | The reported long-axis length differs from the reference length for the matched lesion by at most 30%. |
| | Shown | The final red slice view is axial and lies within the lesion's superior–inferior extent, and the agent saves a screenshot. |
| Liver resection planning | Tumor resected | At most 1% of the reference tumor lies in the remaining liver, and the tumor is on the resected side: at least half of it lies in the resected region, or, when the liver mask excludes the tumor, it lies within 2 mm of the resected region. |
| | Margin | The reference tumor is at least 5 mm from the remaining liver. The requested margin is 10 mm, but the segmented tumor may fall several millimeters short of the reference boundary. |
| | Trunk spared | At most 1% of the reference portal trunk lies in the resected region. The trunk is the portal vein after morphological opening with a 3 mm-radius ball, so thin peripheral branches that are legitimately resected do not count. |
| | Volumetry | The reported remaining-liver percentage is within 3 percentage points of the fraction computed from the saved resection regions. |
| Catheter navigation | Scored range | The reference annotation covers only part of each vessel, whereas the segmented route may continue below the iliac arteries or above the target branch. Only centerline points between the lowest annotated slice of the access vessel and the highest annotated slice of the target branch are scored. |
| | Endpoints | The first scored point lies within 1 mm of the reference access vessel (left common or external iliac artery), and the last scored point lies within 1 mm of the reference target branch (left common carotid artery). |
| | In lumen | At least 95% of the scored points lie within 1 mm of a reference vessel voxel. |
| | Catheter at target | The catheter is fully inserted ($\geq 95\%$ of the path length), and its saved tip lies within 1 mm of the target branch; a tip above the annotated extent is represented by the last scored point. |

Across the 20 heart export runs, DSC values ranged from 92.9 to 95.1. Measured long-axis lengths of lung tumors were 10.3–25.8% shorter than the reference measurements. The liver resection margins ranged from 11.0 to 42.8 mm. In all catheter runs, every scored centerline point lay within 1 mm of a reference vessel voxel, and the catheter reached full insertion.

## S6.3 Supplementary run statistics

SlicerAgentKit exposes Slicer operations and segmentation tools as bridge actions, and each workflow is written once as a skill that any compatible agent framework can load. The four frameworks in Table S7 come from different developers, include both proprietary and open-source agents, and run three model families. Each framework executed the same skills and completed all 20 runs without changes to SlicerAgentKit.

Across the four frameworks, segmentation backends accounted for 11–26% of run time on average. Mean run times ranged from 5.7 to 13.9 minutes. Across 80 runs, the agents initiated 5,755 bridge actions. Of the 69 actions that failed in 26 runs, 60 succeeded on a subsequent attempt within the same run. All 80 runs passed the workflow checks. Because a workflow is defined as a skill over registered actions, users can add their own workflows or switch to another agent framework without changing SlicerAgentKit.

TABLE S7
Process metrics of the agent frameworks on the Slicer use cases (mean ± SD over 20 runs per agent).

| Agent | Model | Wall (min) | Bridge actions | Failed actions | Recovered actions | Tool time (s) | Backend time (s) | Prompt tok. incl. cache (M) | Uncached prompt tok. (k) | Output tok. (k) |
|---|---|---|---|---|---|---|---|---|---|---|
| Claude Code | Claude Opus 5 | 13.9±3.8 | 86±34 | 0.2±0.4 | 0.1±0.3 | 219±105 | 84± 31 | 5.3±2.8 | 135± 45 | 37.2±17.6 |
| Codex CLI | GPT-5.6 Sol | 5.7±1.5 | 58±18 | 0.1±0.4 | 0.1±0.4 | 219±107 | 79± 32 | 1.4±0.7 | 72± 35 | 9.2± 4.9 |
| OpenClaw | GPT-5.6 Sol | 7.8±1.9 | 73±31 | 0.5±0.9 | 0.3±0.7 | 468±272 | 118±104 | 1.2±0.5 | 111± 35 | 10.0± 4.6 |
| Antigravity CLI | Gemini 3.8 Flash | 10.8±5.1 | 71±37 | 2.6±4.4 | 2.5±4.1 | 173±67 | 76± 29 | 6.9±7.3 | 445±199 | 64.2±42.0 |

Failed: bridge actions that returned an error; recovered: failed actions later rerun successfully. Backend time: time spent in segmentation backends. Action counts and tool time exclude automatic catheter animation updates. Wall time covers the full run.


\end{document}